\documentclass[12pt,letterpaper]{article}
\usepackage[a4paper, total={7in, 10in}]{geometry}
\usepackage[super,comma,sort&compress]  
   {natbib}

\usepackage{lmodern}
\usepackage{microtype}
\usepackage{float} 
\usepackage{placeins}
\usepackage{setspace}
\usepackage[table]{xcolor}
\definecolor{dimensionblue}{RGB}{225,237,248}
\usepackage{graphicx}
\usepackage{booktabs}
\usepackage{enumitem}
\usepackage{longtable}
\usepackage{array}
\usepackage[most]
{tcolorbox}
\usepackage{multirow}
\usepackage{authblk}
\usepackage{caption}
\usepackage{booktabs}
\usepackage{tabularx}
\usepackage{array}
\usepackage{threeparttable}
\definecolor{sectionblue}{HTML}{245A73}
\definecolor{accentteal}{HTML}{187C78}
\definecolor{qblue}{HTML}{1F4E79}    
\definecolor{qorange}{HTML}{C55A11}  
\definecolor{keyred}{HTML}{B22222}   
\definecolor{okgreen}{HTML}{2E7D32}  
\newcolumntype{Y}{>{\raggedright\arraybackslash}X}
\usepackage{enumitem}
\usepackage[hidelinks]{hyperref}
\newtcolorbox{qabox}[2]{
  enhanced, breakable,
  colback=#1!4!white, colframe=#1,
  boxrule=0.6pt, arc=2pt,
  left=6pt, right=6pt, top=8pt, bottom=4pt,
  fonttitle=\bfseries\small,
  title={#2},
  attach boxed title to top left={xshift=4mm, yshift=-2.5mm},
  boxed title style={colback=#1, boxrule=0pt, arc=1pt},
  before skip=10pt, after skip=10pt
}

\newtcolorbox{researchbox}{
  enhanced,
  colback=blue!3!white,
  colframe=blue!55!black,
  colbacktitle=blue!55!black,
  coltitle=white,
  title=\textbf{Two Questions, Two Perspectives},
  fonttitle=\bfseries,
  boxrule=0.8pt,
  arc=3mm,
  left=8pt, right=8pt, top=8pt, bottom=8pt,
  before skip=12pt,
  after skip=16pt,
  drop shadow={black!15!white},
}

\newtcolorbox{perspectivebox}[2]{
  enhanced,
  colback=#1!6!white,
  colframe=#1!60!black,
  colbacktitle=#1!60!black,
  coltitle=white,
  title={#2},
  fonttitle=\sffamily\bfseries\small,
  boxrule=0.5pt,
  arc=2mm,
  left=6pt, right=6pt, top=5pt, bottom=5pt,
}

\makeatletter
\renewcommand{\maketitle}{\bgroup\setlength{\parindent}{0pt}
\begin{flushleft}
  {\LARGE\bfseries \@title\par}
  \vspace{0.6em}
  \@author
\end{flushleft}\egroup}
\makeatother
\title{Intelligent but Unanchored: Rethinking Data and Benchmarks for AI-Driven Materials Discovery}

\date{}
\author[1,*]{Ludi Wang}
\author[3,*]{Yang Gao}
\author[7,*]{Pengfei Huang}
\author[2,*]{Chengbo Li}
\author[5,*]{Kaixiang Qiu}
\author[1,9]{Xueqing Chen}
\author[3]{Xin Guan}
\author[6]{Yiqing Lu}
\author[1,9]{Yuruo Tu}
\author[1,9]{Zixuan Yuan}
\author[1,9]{Yaxin Huang}
\author[9,10]{Zihao Zhang}
\author[9,10]{Bingzhi Chen}
\author[2,**]{Nian Ran}
\author[5,**]{Jian Xu}
\author[4,**]{Bin Wang}
\author[7,**]{Yanan Chen}
\author[8,**]{Guixuan Wu}
\author[11,**]{Jian Jiang}
\author[2,**]{Jianjun Liu}
\author[1,**]{Yi Du}

\affil[1]{Computer Network Information Center,
Chinese Academy of Sciences} 
\affil[2]{State Key Laboratory of High Performance Ceramics,
Shanghai Institute of Ceramics, Chinese Academy of Sciences,
Shanghai 200050, China} 
\affil[3]{CAS Key Laboratory of Nanosystem and Hierarchical Fabrication, National Center for Nanoscience and Technology (NCNST),
Beijing 100190, China}
\affil[4]{School of Ecology and Environment, Xizang University, Lhasa 850000, China}
\affil[5]{Institute of Automation, Chinese Academy of Sciences}
\affil[6]{Tianjin University, Tianjin 300072, China} 
\affil[7]{State Key Laboratory of High-Performance Roll Materials
Composite Forming, Tianjin 300072, China}
\affil[8]{State Key Laboratory of Coal Conversion,
Institute of Coal Chemistry, Chinese Academy of Sciences,
Taiyuan 030001, China}
\affil[9]{University of Chinese Academy of Sciences,
Beijing 100049, China}
\affil[10]{Hangzhou Institute for Advanced Study, University of Chinese Academy of Sciences, Hangzhou, 310024, China}
\affil[11]{Institute of Chemistry, Chinese Academy of Sciences,Beijing 100190, China}
\affil[*]{These authors contributed equally to this work.}
\affil[**]{Corresponding authors.}
\begin{document}
\maketitle



\begin{abstract}
Artificial intelligence (AI) can now design crystals, plan syntheses, and run
robotic experiments. Yet progress is still judged by accuracy and leaderboard
rank, which do not show whether a new material has been discovered. What AI can
learn and prove depends on the evidence its data contain. We review 130 datasets
and benchmarks, classify them by task type, workflow stage, and data type, and
score each for task intelligence and experimental orientation, finding the
two almost unrelated ($r = 0.055$). Materials AI has become intelligent but
unanchored: the most advanced tasks are judged by computational proxies, while
rich experimental records are rarely used for decisions. Benchmarks have grown
fast, but almost none sends its top-ranked candidates to the laboratory. A higher rank
is therefore not yet proof of discovery. Most data also omit process
conditions, failed attempts, uncertainty, and matched predictions and
measurements, so they teach models to recommend but not to revise. The
bottleneck is how data are organized, not how much data exist. We call for
benchmarks that act as shared validation infrastructure and for data that
record decisions and their outcomes. All assessments are available through
DCAI4M.

\end{abstract}
\begin{tcolorbox}[colback=gray!5,colframe=black!60,boxrule=0.5pt,arc=0pt,
                  left=6pt,right=6pt,top=4pt,bottom=4pt,
                  title={\textbf{Key points}},fonttitle=\sffamily]
\begin{itemize}[leftmargin=*,itemsep=3pt]
  \item \textbf{Task Intelligence and Experimental Orientation Are Distinct: }Combining a three-dimensional taxonomy with a two-axis dataset assessment, this review reveals a disconnect between task intelligence and experimental orientation in existing datasets. \textbf{More sophisticated AI decision-making does not necessarily bring us closer to experimentally validated discovery.} The sophistication of a system’s decisions and the extent to which they are grounded in experimental evidence should therefore be assessed separately.
  \item \textbf{Materials AI Benchmarks Should Become Shared Validation Infrastructure:} Training data provide examples for models to learn from. Benchmarks should go beyond static scoring by providing reusable task definitions, experimental budgets, and validation protocols so that different teams can evaluate discovery capabilities under comparable conditions.
  \item \textbf{Computational Scores Can Screen Candidates but Cannot Validate Discoveries: }Computational benchmarks can compare prediction and search performance. Establishing whether a candidate can be synthesized and meets performance targets requires matching predictions to experimental measurements for the same candidate under comparable conditions.
  \item \textbf{Data Infrastructure Should Link Decisions to Evidence:} The next generation of data infrastructure for AI in materials science should connect decisions to the evidence that informs them, not merely aggregate outcomes. Existing experimental archives should be reused for retrospective evaluation and as a foundation for closed-loop discovery, in which experimental results guide subsequent decisions.

\end{itemize}
\end{tcolorbox}
\section{Introduction}
Materials discovery goes beyond finding materials with target properties. It is an evidence-driven process that connects composition, structure, synthesis, processing, and performance. Artificial intelligence (AI) increasingly supports this process by learning complex relationships, identifying promising candidates, and guiding calculations and experiments\cite{butler2018machine,schmidt2019recent}.




\textbf{Data form the foundation through which AI understands the materials world.} They define which materials and phenomena models can represent, which relationships they can learn, and which candidates they can propose\cite{himanen2019computer,draxlNomadLaboratory2019,:/DataExpress/doi/10.3724/de-20260023}. They also determine whether predictions can be interpreted, tested, and refined through experimental feedback. Data therefore do more than affect model performance: they shape the scope and nature of AI-enabled materials discovery. For example, datasets containing only computed properties may support property prediction but offer little guidance on synthesis routes or experimental feasibility. Linking material identities and properties to synthesis conditions, measurement context, uncertainties, and experimental outcomes enables broader support\cite{wilkinson2016fair,stach2021autonomous}. Such connections can underpin hypothesis generation, candidate selection, experimental validation, and learning from results\cite{macleodSelfDrivingLaboratory2020}.

\textbf{This distinction matters because materials discovery is inherently iterative.} AI's participation in this cycle depends on whether relevant evidence is generated, recorded, and connected across its stages. The data foundation thus helps define the role AI can play in discovery. It shapes whether models merely recognize patterns in existing observations or can also prioritize unexplored possibilities and guide experimental validation. Greater involvement of domain experts can further enhance the value of data for AI-enabled materials discovery\cite{11715709}. As data collections grow, the central challenge is to build a representative, contextualized, traceable, and connected evidence base that supports scientific decision-making.

\textbf{Materials data therefore cannot be assessed by scale alone.} Simulated data offer systematic coverage across broad compositional or structural spaces. However, computational assumptions may limit their direct transfer to experimental settings. Real-world data capture actual materials and processes but are often fragmented and heterogeneous. Their coverage of synthesis, processing, measurements, and outcomes is also uneven\cite{wilkinson2016fair}. Mixed data resources can bridge computational and experimental evidence, provided that provenance, uncertainties, and relationships are clearly documented. Data requirements also vary across materials systems. Resources suitable for property prediction in one domain may not support synthesis planning or discovery validation in another.
\begin{figure}[htbp]
  \centering
  \includegraphics[width=1\textwidth]{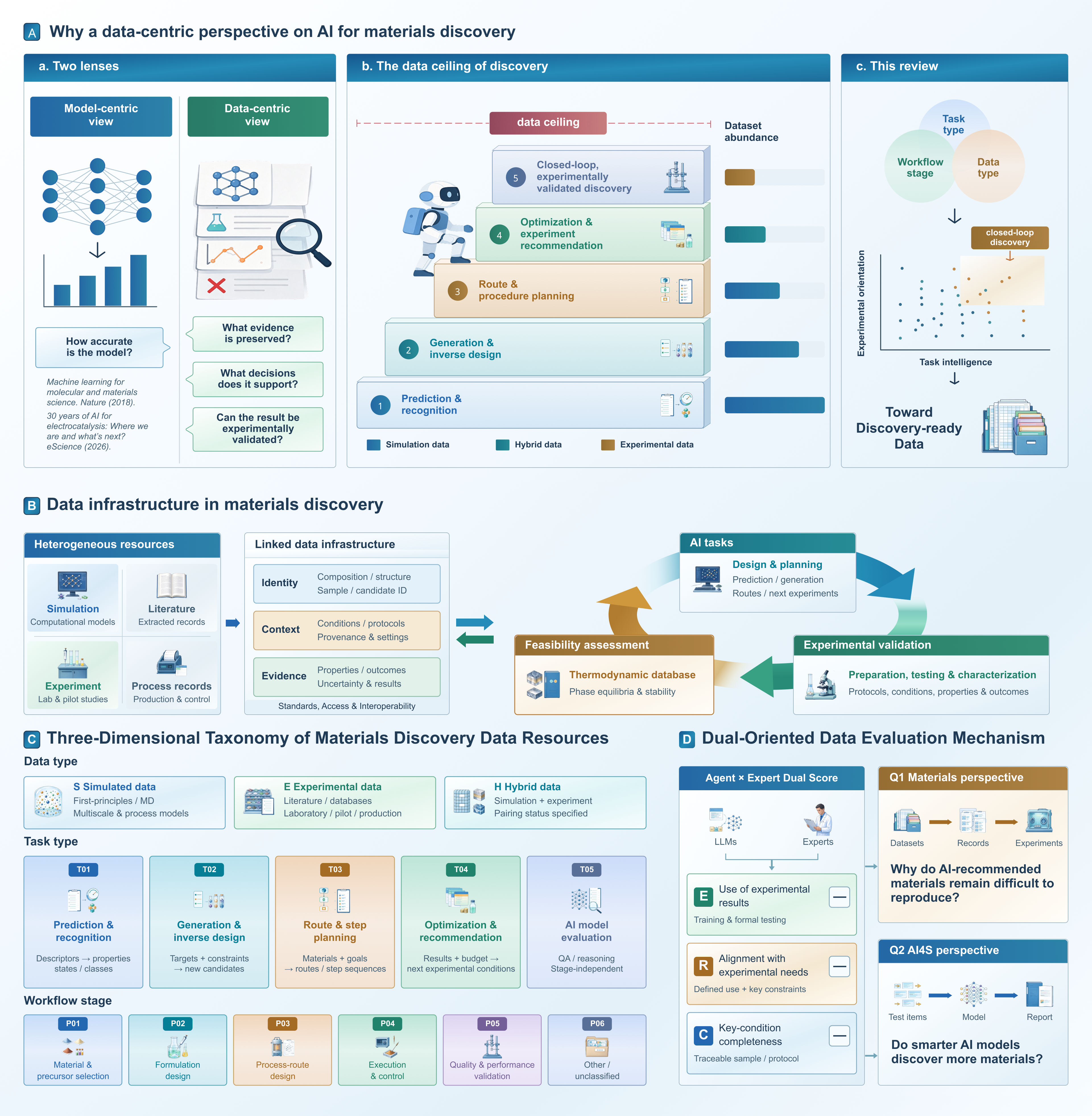}
  \caption{Overview of this review. (A) Motivation for a data-centric perspective. (B) Data infrastructure for materials discovery. (C) Three-dimensional taxonomy of materials discovery data resources.(D) Dual-oriented data evaluation mechanism.}
  \label{fig:introduction-framework}
\end{figure}

Most existing reviews of AI for materials organize progress around models---architectures,
training strategies, and leaderboard performance~\cite{ramprasad2017machine,butler2018machine,
schmidt2019recent,batra2021emerging,choudhary2022recent,hippalgaonkar2023knowledge,wang2023scientific}.
This lens is informative for prediction, but it obscures a more fundamental constraint:
\textbf{what an AI system can learn, propose, and ultimately validate is bounded by the
evidence its data preserve.}
A generative model cannot learn to revise a synthesis plan if failed attempts were never
recorded; a benchmark cannot certify discovery if its oracle is itself a computational proxy.
As the field shifts from property prediction toward planning, optimization, and autonomous
experimentation, these data-level constraints become binding, yet they remain largely
invisible when progress is measured by model accuracy alone.
Indeed, our analysis shows that the task intelligence of existing datasets is almost
uncorrelated with their experimental orientation, indicating that more
sophisticated tasks do not automatically translate into experimentally grounded discovery.
We therefore argue that the central question is no longer only
\textit{``how well do models perform?''} but
\textit{``what kind of discovery do the available data allow models to perform---and to prove?''}
Accordingly, this review is organized around two questions:


\begin{researchbox}
\begin{tcbraster}[raster columns=2, raster equal height, raster column skip=8pt]
  \begin{perspectivebox}{teal}{Materials perspective}
    \textbf{Q1.\ Why do AI-recommended materials remain difficult to reproduce?}

    \smallskip
    {\small \textit{Focus:}
    \begin{itemize}[leftmargin=*, itemsep=1pt, topsep=2pt]
      \item Do current datasets adequately describe the materials we aim to synthesize and reproduce?
      \item What process data are missing between predicted candidates and actionable synthesis protocols?
      \item Under what conditions can synthesis outcomes be reliably reproduced?
    \end{itemize}}
  \end{perspectivebox}
  \begin{perspectivebox}{orange}{AI4S perspective}
    \textbf{Q2.\ Do smarter AI models discover more materials?}

    \smallskip
    {\small \textit{Focus:}
    \begin{itemize}[leftmargin=*, itemsep=1pt, topsep=2pt]
      \item Does higher task intelligence lead to more experimentally grounded materials discovery?
      \item Where can AI researchers make progress now?
    \end{itemize}}
  \end{perspectivebox}
\end{tcbraster}
\end{researchbox}
To our knowledge, this is the first review to examine AI-enabled materials discovery explicitly through the lens of data as scientific infrastructure. As shown in Fig.~\ref{fig:introduction-framework}, we systematically assess whether existing datasets and benchmarks support the progression from prediction to experimentally validated discovery. We organize these resources along three complementary dimensions: \textit{\textbf{task type, workflow stage, and data type}}. This framework allows us to examine how data generation, representation, quality, coverage, provenance, and connectivity shape this progression. Beyond dataset contents, we assess the evidence these resources preserve, the decisions they support, and the limitations they impose on evaluating discovery capabilities.

Our analysis identifies \textbf{persistent gaps in the evidence base for materials discovery.} These include inadequate coverage of important materials spaces, incomplete synthesis and processing records, and limited uncertainty reporting. Unsuccessful experiments and iterative research processes are also poorly documented. Fragmented data practices and discrepancies between computational and experimental evidence further hinder the translation of model outputs into validated materials. These gaps affect more than the reliability of individual predictions. They also constrain AI's ability to learn continuously from experimental feedback and contribute to discovery over time.

By positioning data as the foundation of AI-enabled materials discovery, this review shifts attention from models alone to the scientific infrastructure that makes their capabilities useful. We assess the levels of discovery that current datasets and benchmarks support and identify missing evidence for experimental guidance and validation. We also propose principles for collecting, curating, connecting, and maintaining discovery-relevant data. Through a systematic review of datasets and benchmarks, we identify the data foundations needed for AI to move beyond learning established relationships and support the discovery and experimental validation of new materials.
\section{A Taxonomy-Based Review of Datasets for Materials AI}
\subsection{A Taxonomy of Materials Discovery Data Resources}
To systematically characterize the data foundations of AI for materials discovery and development, this review adopts three related but conceptually distinct dimensions: \textit{\textbf{task type, workflow stage, and data type}}.
These dimensions address, respectively, what the data are used for, where they are used in the workflow, and what evidence they are derived from. The framework describes the potential uses of data resources and provides a common basis for comparing validation practices and identifying data gaps that constrain practical applications (Table~\ref{tab:unified_taxonomy}).
\begin{table}[h]
\centering
\footnotesize
\renewcommand{\arraystretch}{1.15}
\setlength{\tabcolsep}{4pt}
\caption{Taxonomy of this review.}
\label{tab:unified_taxonomy}

\begin{threeparttable}
\begin{tabularx}{\textwidth}{
    @{}l
    >{\hsize=0.70\hsize\linewidth=\hsize}Y
    >{\hsize=1.30\hsize\linewidth=\hsize}Y
    @{}
}
\toprule
Code & Category & Definition or key question \\
\midrule
\rowcolor{dimensionblue}
\multicolumn{3}{@{}l}{\textbf{Dimension I: Task Type---What Are the Data Used For?}} \\
\addlinespace[3pt]
T01 & Prediction and recognition &
Known descriptors $\rightarrow$ properties, states, classes, or rankings \\
T02 & Generation and inverse design &
Targets and constraints $\rightarrow$ new candidate solutions \\
T03 & Route and procedure planning &
Starting materials, targets, and constraints $\rightarrow$ routes or operation sequences \\
T04 & Optimization and experiment recommendation &
Existing results, objectives, and budgets $\rightarrow$ the next experimental conditions \\
T05 & AI model evaluation &
Questions or test scenarios $\rightarrow$ responses, decisions, or action outcomes used to assess model capability \\

\midrule
\rowcolor{dimensionblue}
\multicolumn{3}{@{}l}{\textbf{Dimension II: Workflow Stage---Where Are the Data Used?}} \\
\addlinespace[3pt]
P01 & Material and feedstock selection &
Which materials, components, or precursors should be used? \\
P02 & Formulation design &
How should components be combined, and in what proportions? \\
P03 & Process route design &
Which operations should be used, and in what sequence? \\
P04 & Process execution and control &
How should operating conditions be set and adjusted? \\
P05 & Quality assessment and performance validation &
Does the resulting material meet requirements, and how does it perform? \\
P06 & Other or cross-stage tasks &
Does the task fall outside the specific stages above? \\

\midrule
\rowcolor{dimensionblue}
\multicolumn{3}{@{}l}{\textbf{Dimension III: Data Type---What Is the Evidence Derived From?}} \\
\addlinespace[3pt]
S & Simulation data &
Results derived from computational models \\
E & Experimental data &
Records derived from physical preparation, measurement, or production \\
H & Hybrid simulation--experimental data &
Data containing both simulation and experimental records; the pairing relationship and matching criteria should be specified \\
\bottomrule
\end{tabularx}
\end{threeparttable}
\end{table}
\paragraph{Dimension I: Task Type---What Are the Data Used For?} Task types are defined by the input--output mapping that a model is expected to perform. We distinguish five categories: prediction and recognition, generation and inverse design, route and procedure planning, optimization and experiment recommendation, and AI model evaluation. T01--T04 describe major functions in materials research and development, whereas T05 identifies tasks whose immediate purpose is to measure model capabilities.
\paragraph{Dimension II: Workflow Stage---Where Are the Data Used?}
Workflow stages are defined by the decisions addressed within materials research and development. They cover material and feedstock selection, formulation design, process route design, process execution and control, and quality assessment and performance validation. In practice, these stages typically form iterative loops rather than a strictly one-way sequence.
\paragraph{Dimension III: Data Type---What Is the Evidence Derived From?}
Data types are classified by the origin of the underlying records: simulation data (S), experimental data (E), and hybrid data containing both (H). Data provenance should be distinguished from representation. For example, measured results extracted from publications belong to E, whereas computed results extracted from publications belong to S. Question--answer pairs, images, and text describe how data are represented; they do not, by themselves, determine the source of evidence.

\subsection{Prediction and Recognition}
\label{subsec:prediction_recognition}

Prediction and recognition map known descriptors to properties, states, classes, or
rankings. It is the most mature task family and the foundation on which most other tasks
build: generative models are conditioned on predicted properties, and optimization
policies rely on surrogate models to choose the next experiment. Within the resources
reviewed here, prediction is concentrated in material selection, with smaller roles in
formulation assessment, process-option screening, and quality assessment. Because the
model only has to reproduce a label, the value of a prediction dataset depends on two
questions: \emph{where the labels come from}, and \emph{what context accompanies them}.
These determine what a low prediction error actually certifies.

\paragraph{Scale through computation.}
Most prediction resources derive their scale from computational labeling. General
repositories such as OQMD~\cite{t01Saal2013OQMD}, the Materials
Project~\cite{t01Jain2013MaterialsProject}, JARVIS~\cite{t01Choudhary2020JARVIS}, and
Alexandria~\cite{t01Schmidt2024Alexandria} connect inorganic structures with calculated
properties, supporting prescreening, candidate ranking, and pretraining. They have become
the default testbeds for representation learning, from graph-based crystal-property
prediction on OQMD~\cite{t01Zhang2026CrystalPrediction} to multiscale structural models
such as PRISM~\cite{t01Sole2026PRISM}, and Alexandria has enabled systematic analysis of
how training-data scale and representation affect accuracy~\cite{t01Schmidt2024Alexandria}.CGCNN, MEGNet and ALIGNN~\cite{t01Xie2018CGCNN,t01Chen2019MEGNet,t01Choudhary2021ALIGNN} — were trained and benchmarked on the Materials Project, JARVIS-DFT and QM9, while ElemNet and the descriptors of Ward et al.~\cite{t01Jha2018ElemNet,t01Ward2016Framework} targeted OQMD, with ElemNet predicting formation enthalpies directly from composition.    
Specialized databases extend this approach to narrower targets and material classes:
hybrid-functional band gaps of semiconductors in SNUMAT~\cite{t01Kim2020SNUMAT},
two-dimensional materials in C2DB~\cite{t01Haastrup2018C2DB}, organic--inorganic
perovskites in HOIP~\cite{t01Kim2017HOIP}, gas storage and electronic structure of
metal--organic frameworks in hMOF and QMOF~\cite{t01Wilmer2011MOF,t01Rosen2021QMOF},
calculated polymer properties in the Polymer Dataset~\cite{t01Huan2016PolymerDataset},
and molecular quantum-chemical labels in QM9 and OMol25~\cite{t01Ramakrishnan2014QM9,t01Levine2025OMol25}.
Such resources also make controlled model comparisons possible, for example of graph
networks on C2DB work functions~\cite{t01Fung2021GNN} or of band-gap prediction across
levels of theory for MOFs~\cite{t01Rosen2022QMOF}.

A distinct class of atomistic resources records configurations together with energies
and forces rather than scalar properties, and therefore serves every workflow stage that
requires simulation. MPtrj supports CHGNet applications in relaxation, molecular
dynamics, and diffusion~\cite{t01Deng2023CHGNet}; OMat24 greatly expands the
configurations available for training interatomic potentials~\cite{t01BarrosLuque2026OMat24};
and OC20, Catalysis-Hub, and AdsorbML provide catalytic energies, forces, relaxation
trajectories, and adsorption geometries for surface
chemistry~\cite{t01Chanussot2021OC20,t01Winther2019CatHub,t01Lan2023AdsorbML}. The same
computational foundation underpins stability screening: GNoME assesses computational
stability at scale~\cite{t01Merchant2023GNoME}, DXMag Computational HeuslerDB adds phonon
evidence to Heusler screening~\cite{t01Xiao2025Heusler}, high-entropy materials data
extend prediction to complex compositions~\cite{t01Li2024HighEntropyMaterials}, and
Hautier et al.\ combined structural information, machine learning, and density
functional theory (DFT) to identify plausible missing ternary
oxides~\cite{t01Hautier2010TernaryOxides}.

Computation provides scale and consistency, but each label inherits the approximations of
the method that produced it, and each resource certifies only what it was built to
represent. Accuracy on relaxed structures does not establish reliability for defects,
thermal motion, or long trajectories. Likewise, novelty, predicted thermodynamic stability,
and synthesizability are distinct properties: a candidate that is new and lies on the
convex hull may still be impossible to make. As discussed below, the gap between
calculated and measured labels is quantified only in aggregate for most of these
resources.

\paragraph{Context through experiment.}
Experimental labels are far fewer, but they carry what computational labels lack: the
composition, processing, and measurement context of a real specimen. The value of this
context is clearest beyond material selection. In formulation assessment,
GOLD pairs deep eutectic solvent compositions and temperatures with measured
properties~\cite{t01Faraji2026DESBenchmark}, and Dave et al.\ linked electrolyte
proportions and LiPF$_6$ molality to measured conductivity~\cite{t01Dave2022Clio}. Using experimental mixture data from the Dortmund Data Bank~\cite{t01DDB}, Specht et al. predicted thermodynamically consistent activity coefficients~\cite{t01Specht2024HANNA}. Hoffmann et al. predicted excess Gibbs energies and phase equilibria from component structures, composition, and temperature~\cite{t01Hoffmann2026HANNA}. These predictions support formulation assessment without establishing processing feasibility or end-use performance.In
process-option screening, reaction datasets on Buchwald--Hartwig coupling and
Pd-catalyzed direct arylation relate substrates, catalysts, and conditions to measured
yields~\cite{t01Ahneman2018CrossCoupling,shieldsBayesianReactionOptimization2021}. For polymers, PoLyInfo supplies experimental records with preparation and measurement conditions~\cite{t01Ishii2024PoLyInfo}. A study on polyamides showed that tensile modulus was harder to predict than transition temperatures or density, highlighting the importance of capturing property-specific structural and experimental information in predictive modeling~\cite{t01Lee2021Polyamide}. These resources are informative within their sampled space, but coverage of tested formulations, substrates, or laboratories does not establish transfer to new mixtures, conditions, or instruments, particularly when procedures, failed runs, and condition interactions are not recorded.

Experimental data also define what predictive accuracy can certify. ICSD provides
experimental structures against which proposed or predicted compounds can be
checked~\cite{t01Hellenbrandt2004ICSD}, and graph-based identifiers can link corresponding
structures across databases for deduplication, although linking structures does not
harmonize their labels~\cite{t01Muraoka2026StructureIdentifiers}. Calibration against
measurement exists mainly in aggregate. Kirklin et al.\ reported a mean absolute deviation
of 0.096~eV~atom$^{-1}$ between calculated and experimental formation energies, close
to the 0.082~eV~atom$^{-1}$ observed between independent
experiments~\cite{t01Kirklin2015OQMD}. Such comparisons are valuable, but they establish
neither the uncertainty of an individual record nor transfer across chemistries.
Prospective validation of predictions is rarer still: Ahmed et al.\ experimentally
assessed selected MOF hydrogen-storage predictions after large-scale computational
screening~\cite{t01Ahmed2019HydrogenStorage}, without validating the full library or its
reproducibility across conditions.Severson et al. used early-cycle measurements from 124 lithium-ion cells to predict and classify cycle life~\cite{t01Severson2019BatteryLife}. Benchmark suites such as Matbench combine tasks with
different provenance and targets~\cite{dunnBenchmarkingMaterialsProperty2020}, so performance on them
requires task-specific interpretation rather than being read as experimental validation.
Oviedo et al. combined ICSD-derived simulated patterns with experimental XRD to classify crystallographic dimensionality and space groups~\cite{t01Oviedo2019XRD}. Li et al. detected and quantified irradiation-induced defects from experimental electron microscopy images~\cite{t01Li2018DefectAnalysis}. Such characterization-linked labels remain less extensively represented than computed property labels among the resources reviewed here.

\textit{Data takeaway.} Prediction data are abundant where labels can be computed and
scarce where they must be measured. As a result, low prediction error on current
benchmarks mostly certifies agreement with a computational reference, not with the
behavior of a real specimen. For prediction to support discovery rather than only
prescreening, records need to carry the context that makes a label interpretable---the
composition, processing history, and measurement conditions of the specimen---together
with record-level uncertainty and, where possible, paired calculated and measured
values for the same material.

\subsection{Generation and Inverse Design}
\label{subsec:generation_inverse_design}

Generation and inverse design reverse the usual mapping from structure to property:
the model receives a target and must propose a material, formulation, process, or
architecture expected to achieve it. Generative approaches support this search by
learning design representations and proposing candidates beyond a fixed
catalogue~\cite{t02inverse_review}. Early molecular work demonstrated how continuous
latent representations enable property-guided exploration of chemical
space~\cite{t02molecular_vae}. The same target can act at several workflow stages.
A specified glass-transition temperature, for example, can guide polymer selection,
blend composition, processing, and validation. Assessing the practical value of a
dataset therefore requires distinguishing three elements: the \emph{design variable}
the model may choose, the \emph{target} it should meet, and \emph{evidence that the
proposed design was realized and tested}. Computational resources can support
generation without the third element, but cannot alone establish experimental
feasibility.

\paragraph{What is being designed: from atoms to architectures.}
Atomic structure is supported by several large data resources. The Materials Project
and the Open Quantum Materials Database pair crystal structures with
density-functional-theory energies, providing simulation data (S) for stability
screening~\cite{t01Jain2013MaterialsProject,t01Saal2013OQMD}. MP-20, a Materials Project subset, is used by CDVAE,
DiffCSP, and FlowMM to study crystal generation through variational diffusion,
joint equivariant diffusion, and Riemannian flow matching,
respectively~\cite{t02cdvae,t02diffcsp,t02flowmm}. Their use of a shared corpus shows
how structural data support different generative formulations, although generating
a plausible structure does not itself demonstrate control over functional
properties. For property-conditioned generation, MatterGen trains on Alex-MP-20
structures and uses subsets with magnetic, electronic, or mechanical
labels~\cite{t02mattergen}. Analogous computational corpora exist for other material
classes: Wilmer et al.\ simulated methane adsorption in 137,953 hypothetical
metal--organic frameworks (MOFs) assembled from 102 building blocks~\cite{t01Wilmer2011MOF},
QMOF provides electronic labels such as band gaps~\cite{t01Rosen2021QMOF}, and QM9 pairs
133,885 small molecules with calculated quantum-chemical properties~\cite{t01Ramakrishnan2014QM9}.
Hoogeboom et al.\ use QM9 to train and evaluate an equivariant diffusion model that
jointly generates atomic coordinates and atom types~\cite{t02edm}. In polymers,
PI1M expands structural coverage through approximately one million repeat units
generated by a model trained on PoLyInfo~\cite{t02pi1m}; PolyTAO uses this corpus
alongside property supervision for targeted design~\cite{t02polytao}. Here, the
training corpus for one generative model is itself the output of another, so
coverage reflects learned structural plausibility rather than demonstrated
preparation.

Beyond atomic structure, the design variable can be a formulation, a process setting,
or an internal architecture, each requiring different linked observations.
Designing a polymer blend for a target glass-transition temperature requires
component identities, fractions, and measurements on the same sample. PoLyInfo links
experimental polymer records (E) to preparation and measurement
conditions~\cite{t01Ishii2024PoLyInfo}, while PI1M can suggest candidate
components~\cite{t02pi1m}; selecting proportions still requires formulation-level
evidence. Erps et al.\ illustrate its value by coupling experimental fabrication and
testing with multiobjective optimization to propose mixtures for additive
manufacturing~\cite{t02erps}. Although sequential experiment recommendation belongs
primarily to T04, this work shows how measured mixture responses can guide the
design of formulations with competing objectives. When the design variable is
internal architecture, the constituent material can remain fixed while geometry
varies. METASET samples unit cells across shape and simulated mechanical properties
to design structures with target displacement profiles~\cite{t02metaset}, and MIND
explores truss, shell, tube, and plate geometries for prescribed elastic
responses~\cite{t02mind}. Bastek and Kochmann extend this setting to nonlinear
stress--strain targets using video diffusion trained on deformation-field
sequences~\cite{t02video_diffusion}. These architectural examples require data that
preserve loading conditions and response histories as well as geometry; their
training evidence remains simulation-based.

\paragraph{From designed candidates to realized materials.}
A generated design becomes a material through preparation, processing, and
measurement, each introducing evidence requirements beyond a structure--property
pair. Preparation is the first gap. CoRE MOF prepares experimental crystal
structures for simulation by removing solvent from crystallographic models where
appropriate~\cite{t02core}; reconstructing a laboratory activation route requires
records of the removal steps and evidence that the framework retained its
structure. Complementary evidence is provided by Kononova et al.'s text-mined
synthesis dataset, which connects target materials to precursors, operations, and
operating conditions~\cite{kononova_text-mined_2019}. Raccuglia et al.\ further show that
failed experiments can inform synthesis-outcome prediction~\cite{raccuglia2016machine}.
These studies primarily support synthesis prediction and planning, but identify
constraints that generated candidates must ultimately satisfy.

Processing is the second gap. Choosing a temperature, hold time, or cooling rate
requires linking applied settings to the resulting specimen properties. PoLyInfo
records preparation and measurement conditions~\cite{t01Ishii2024PoLyInfo}, but these fields
play different roles: processing temperature is a candidate design variable,
whereas measurement temperature determines how a response should be interpreted.
PSP-GEN provides a direct generative example by learning and inverting a
process--structure--property relationship for simulated two-phase materials with
targeted effective permeability~\cite{t02pspgen}. Its demonstration illustrates
the importance of preserving links between processing descriptors, microstructures,
and properties. Extending such design to physical materials requires comparable
specimen-level experimental records, with processing and measurement conditions
kept distinct.

Validation is the final step. Experimental entries in the Inorganic Crystal
Structure Database (ICSD) provide references for checking proposed atomic
arrangements~\cite{t01Hellenbrandt2004ICSD}, but structural agreement does not establish that a
target property was achieved. Forward-model checks can constrain inverse design:
Liu et al.'s tandem network links an inverse model to a forward optical model,
addressing nonunique structure--response mappings through response-based
training~\cite{t02tandem}. Such computational checks still require experimental
confirmation. For a target bulk modulus of 200~GPa, MatterGen reported 169~GPa for
the synthesized, compositionally disordered sample~\cite{t02mattergen}, illustrating
why the design target and measured response should be retained separately.
A-Lab demonstrates a complementary workflow connecting computationally selected
targets to automated synthesis and characterization~\cite{szymanski_autonomous_2023}. MOCLIP supplies
experimental training evidence directly, pairing fabricated silicon nanophotonic
patterns with measured transmission spectra~\cite{t02moclip}. These experimental
pairs are E; hybrid simulation--experimental data (H) arise when both kinds of
records are included. Meaningful paired comparisons require explicit matching of
geometry, specimen state, and test conditions between calculations and
measurements.

\textit{Data takeaway.} The main gap is continuity of evidence from a proposed
design to its realized performance. Large computational corpora support structural
generation and conditioning on calculated properties, while formulation experiments,
synthesis records, and process--structure--property studies supply complementary
evidence. These resources are seldom linked into a complete record for each
generated candidate. Structural plausibility and computational stability are useful
checks, but do not establish that a design can be made and meet its target. Closing
this gap requires datasets that retain the proposed design and target, attempted
preparation route, processing and characterization conditions, and measured outcome,
including unsuccessful attempts. Such records would allow inverse-design methods
to be assessed by both candidate quality and experimental realization.

\subsection{Route and Procedure Planning}
\label{subsec:route_procedure_planning}

Route and procedure planning asks how a target material can actually be made: which
feedstocks to use, which sequence of operations to follow, under which conditions, and
how to confirm that the intended product was obtained. Unlike property prediction, the
object being learned here is a procedure rather than a label. The value of a dataset
therefore depends less on its size than on whether it preserves the order, conditions,
and outcomes of operations---and, ultimately, on whether a proposed route can be checked
against what happened when it was executed.

\paragraph{From literature recipes to executable routes.}
Most route-planning resources are text-mined from the literature, which makes them
large but filtered. Kim et al.\ codified synthesis parameters for 30 oxide
systems~\cite{kim_machine-learned_2017}, and the solid-state and solution-based corpora
of Kononova et al.\ and Wang et al.\ extend this to 19,488 and 35,675 procedures,
respectively, recording targets, precursors, quantities, solvents, operations, and
associated conditions~\cite{kononova_text-mined_2019,wang_dataset_2022}. AlchemyBench
adds equipment and characterization information to 17,667 recipes, with 10
representative recipes additionally evaluated by experts~\cite{10.1145/3746252.3761359},
whereas ZeoSyn focuses on a single material class with 23,961 zeolite synthesis
recipes~\cite{pan_diffsyn_2026}. Tools such as ChemDataExtractor 2.0 further support
the automated extraction and structuring of materials information from scientific
literature~\cite{mavracic_chemdataextractor_2021}, while Lu et al.\ extended text
mining to CVD synthesis recipes for two-dimensional materials~\cite{lu_text_2026}.

Built on these corpora, the tasks have become progressively more demanding. At the
simplest level, models recommend precursors: Prein et al.\ evaluated precursor
recommendation on 1,000 held-out reaction records derived from Kononova et al.'s
dataset~\cite{prein_language_2025}. He et al.\ further used literature-derived
synthesis records to recommend precursors for inorganic materials
~\cite{he_precursor_2023}. A step further, models predict the operations
themselves: Na et al.\ represented thermoelectric synthesis processes as graphs and used
a graph-to-sequence model to predict synthesis operations and
conditions~\cite{na_artificial_2023}. Huo et al.\ also applied machine learning to
predict solid-state synthesis temperatures and heating times
~\cite{huo_machine-learning_2022}. At the level of complete routes, DiffSyn performs
conditional generation of zeolite synthesis routes and conditions~\cite{pan_diffsyn_2026},
and AlchemyBench evaluates end-to-end procedure generation in terms of completeness,
similarity, and feasibility~\cite{10.1145/3746252.3761359}. ProcedureT5 further
addresses the translation of computer-generated reaction routes into executable
experimental procedures, using multi-source data and data augmentation
~\cite{zhang_proceduret5_2026}. Jeon et al.\ combined literature retrieval and
LLM-based recipe generation with iterative experimental feedback for solid-state
synthesis planning~\cite{jeon_closedloop_2026}. Across this progression,
however, evaluation remains largely textual: a predicted route is judged by its agreement
with a reported one. DiffSyn is a notable exception, in which the feasibility of a
generated route was demonstrated through the experimental synthesis of UFI
zeolite~\cite{pan_diffsyn_2026}.

The limits of literature-derived supervision follow from how it is produced. Published
recipes report what worked, often omit conditions that authors considered routine, and
rarely record failed attempts. A model trained on them therefore learns where successful
syntheses lie, but not where the boundary of feasibility is. Sun and David further
discussed the limitations of text-mined synthesis data in terms of data volume,
variety, veracity, and velocity~\cite{sun_critical_2025}. Data augmentation widens
coverage without resolving this problem: Prein et al.\ generated 28,548 solid-state
synthesis recipes with large language models, whose experimental feasibility has not
been independently established~\cite{prein_language_2025}. Generated and observed
procedures should therefore be labelled explicitly and kept distinct during both
training and evaluation.

\paragraph{From executed procedures to verified products.}
Bridging the gap between a written route and a realized material requires data on
execution and characterization, which are far scarcer. A-Lab provides the most complete
example: it integrates computational targets, literature-derived knowledge, machine
learning, robotic execution, and X-ray diffraction (XRD) characterization with phase
identification, phase-fraction analysis, and automated Rietveld refinement, feeding each
characterization result back into subsequent synthesis decisions
(H)~\cite{szymanski_autonomous_2023}. Earlier work by Shimizu et al.\ combined
machine learning and robotics for autonomous materials synthesis
~\cite{shimizu_autonomous_2020}. Chang et al.\ further integrated automated phase
identification and AI agents with human guidance for materials exploration
~\cite{c362-349b}. AlchemyBench approaches the same stage from the
data side, using recorded characterization methods and expected results to evaluate
post-synthesis characterization prediction~\cite{10.1145/3746252.3761359}. Dai et al.\
demonstrated a robotic workflow combining exploratory synthesis with complementary
characterization techniques~\cite{dai_autonomous_2024}. Where physical
execution is impractical, simulated environments supply the interaction instead.
ChemGymRL offers an interactive chemistry environment covering reactions, distillation,
and extraction, in which reinforcement-learning policies can be trained~\cite{beeler_chemgymrl_2024}. Ray and Srinivas combine cost-aware recovery-pathway
identification with Bayesian optimization on three synthetic response surfaces,
linking route planning to process optimization~\cite{ray2026costawarerecoverypathwayidentificationbayesian}. These resources have
complementary strengths and weaknesses: simulated environments provide interaction at
scale but without chemical fidelity, whereas autonomous laboratories provide fidelity at
limited throughput and release few execution records in reusable form.

\textit{Data takeaway.} Existing synthesis data are rich in plans but poor in outcomes.
Literature-mined corpora document feedstocks, procedures, and sometimes characterization,
which makes them well suited to synthesis information extraction, precursor
recommendation, and synthesis-step prediction. They rarely record whether a proposed
procedure was executed successfully, whether the resulting product met the expected
requirements, or how the procedure was subsequently adjusted. This is precisely the
evidence needed to evaluate the practical feasibility and experimental success rates of
complete routes. Until execution logs and failed attempts from autonomous platforms are
shared in reusable form, route-planning models will continue to be judged by their
resemblance to published recipes rather than by whether their routes actually work.

\subsection{Optimization and Experiment Recommendation}
\label{subsec:optimization_experiment_recommendation}

Optimization and experiment recommendation uses prior observations to select the next
experiment or batch under feasibility and budget constraints. Unlike prediction or route
planning, the data must support a \emph{sequence} of decisions, in which each
recommendation changes what is observed next. In adaptive alloy design, for example,
newly measured transformation hysteresis informed subsequent composition
choices~\cite{xueAcceleratedSearchMaterials2016}. Two properties therefore determine
what a dataset or benchmark can establish: \emph{what the policy is allowed to change}---the
material candidate, the formulation, the process sequence, or the measurement
protocol---and \emph{what feedback it receives} after each recommendation, whether from
an analytical function, a calculation, a replayed archive, a fitted emulator, or a new
experiment.

\paragraph{What the policy can change.}
At the materials level, the policy selects candidates for evaluation. Simulated data (S)
support searches over MAX phases and MXenes, multi-objective selection of redox-active
molecules and covalent organic frameworks, and interactive search over crystal
structures~\cite{talapatraAutonomousEfficientExperiment2018,alizadeEfficientDiscoveryProperty2026,agarwalDiscoveryEnergyStorage2021,ntagiantasActiveLearningGuided2026,caoSVGym2026}.
Computational feedback also guides searches for low-thermal-conductivity compounds and
reward-guided generation of crystals with target properties~\cite{sekoPredictionLowThermal2015,chenAcceleratingInverseMaterials2026}.
When the policy also chooses the evaluation fidelity, the relevant budget becomes the
cost of each query rather than the number of queries, a trade-off examined for band
gaps, xenon/krypton separation, and molecular polarizability across computational
fidelities~\cite{liGraphNetworkBased2021,jacobsRoleMultifidelityData2023,gantzlerMultifidelityBayesianOptimization2023,ghahremanpourAlexandriaLibrary2018,sabanzagilBestPracticesMultifidelity2025}.
Multi-fidelity bandit methods explicitly select which fidelity to query under a cost
budget~\cite{kandasamyGaussianProcessBandit2016}. Fare et al.\ used the HOPV-15 dataset to
evaluate such screening decisions with calculated proxies and measured photovoltaic
efficiencies~\cite{fareMultiFidelityMachine2022}.

At the formulation level, the decision concerns composition within a design space.
Simulations permit controlled comparisons over electrolyte compositions, laminate
designs, and particle-size distributions~\cite{stucknerBenchmarkingBayesianOptimization2026,bairdMaterialsScienceOptimization2023},
whereas experimental records (E) support retrospective optimization of oxide catalysts,
Fe--Co--Ni thin films, concrete mixes, and steel compositions~\cite{rohrBenchmarkingAccelerationMaterials2020,wangBenchmarkingActiveLearning2022,volkerDataDrivenDesign2023,dunnBenchmarkingMaterialsProperty2020,wangTrainingFreeActiveLearning2026}.
Prospective campaigns on photovoltaic blends and quaternary electrocatalysts go further
and synthesize the recommended batches~\cite{langnerBeyondTernaryOPV2020,thelenAcceleratingCombinatorialElectrocatalyst2025}.
Similar closed-loop campaigns used measured outcomes to recommend new electrolyte and
photocatalyst formulations~\cite{t01Dave2022Clio,burgerMobileRoboticChemist2020}.
In such combinatorial settings, a single recommendation can initiate an entire library,
so the number of decisions and the number of measurements represent different costs
and should be reported separately.

At the process level, the sequence of operations itself becomes a decision variable.
AlphaFlow used in situ optical measurements to guide reagent additions and wash steps
during quantum-dot shell growth~\cite{volkAlphaFlowAutonomousDiscovery2023}, and NanoChef
jointly optimized reagent order and volume in virtual tests and in closed-loop silver
nanoparticle synthesis~\cite{yooNanoChefAIFramework2026}. When the route is fixed,
recommendations vary only the operating conditions, as in retrospective studies of
silver nanoparticle flow synthesis~\cite{liangBenchmarkingPerformanceBayesian2021}.
An automated thin-film platform likewise optimized processing conditions alongside
composition within an established experimental workflow~\cite{macleodSelfDrivingLaboratory2020}.

At the measurement level, the policy decides what to measure and how to allocate
instrument time. Chawla et al.\ adaptively selected nanoindentation locations and hold
times to map hardness under explicit measurement costs, using both a synthetic ternary
system and a physical Ta--Ti--Hf--Zr thin-film library~\cite{chawlaCostAwareBayesian2026}.
At synchrotron beamlines, CAMEO adaptively selected diffraction measurements across a
composition spread, illustrating how measurement policies allocate instrument time during
phase mapping~\cite{kusneOnTheFlyClosedLoop2020}. Gaussian-process acquisition provides
a related framework for allocating measurements at synchrotron and neutron
facilities~\cite{noackGaussianProcessesAutonomous2021}.

Across these levels, the decision space becomes progressively more experimental, from
choosing which candidate to compute to choosing how an instrument should probe a
specimen. The available resources, however, become fewer and more platform-specific
along the same progression.

\paragraph{What feedback the policy receives.}
The source of feedback determines what a benchmark can claim, and the options form a
hierarchy of increasing realism and decreasing reproducibility. Analytical functions,
such as the Ishigami function and Olympus surfaces with configurable noise, characterize
convergence and noise sensitivity on prescribed landscapes, independent of any materials
workflow stage~\cite{stucknerBenchmarkingBayesianOptimization2026,haseOlympusBenchmarkingFramework2021}.
Computational oracles add chemical content and can reproduce practical complications
such as variable runtimes and simulation failures~\cite{stucknerBenchmarkingBayesianOptimization2026,bairdMaterialsScienceOptimization2023},
but they inherit the approximations of the underlying method. Replaying archived
experiments grounds feedback in measured outcomes, yet confines the policy to recorded
settings, so estimated gains depend on how the archive was originally
sampled~\cite{liangBenchmarkingPerformanceBayesian2021,rohrBenchmarkingAccelerationMaterials2020}.
For example, Shields et al.\ used recorded yields from a high-throughput direct
arylation dataset to compare sequential optimization strategies~\cite{shieldsBayesianReactionOptimization2021}.
Emulators fitted to experimental data, as in Olympus and RECOB, allow unmeasured settings
to be queried, but the feedback then reflects the fitted response surface rather than
the material itself~\cite{haseOlympusBenchmarkingFramework2021,xieRECOBReliableBenchmarking2026}.
For perovskite quantum dots, Epps et al.\ fitted an emulator to data from over 1,000
flow syntheses to evaluate decision policies offline under experimental
variability~\cite{eppsAcceleratedAIDevelopment2021}.
Only prospective campaigns test whether recommended experiments can actually be
fabricated and measured~\cite{langnerBeyondTernaryOPV2020,thelenAcceleratingCombinatorialElectrocatalyst2025,volkAlphaFlowAutonomousDiscovery2023,yooNanoChefAIFramework2026},
and their results are difficult to reproduce without access to the same platform.

Two further choices shape what feedback can reveal. The first is the evaluation
objective. Finding one high-performing composition, recovering a set of high performers,
and acquiring labels to improve a regression model reward different uses of the same
experimental budget, so a policy that excels under one objective need not excel under
another~\cite{rohrBenchmarkingAccelerationMaterials2020,biComprehensiveBenchmarkActive2025}.
When the goal is to improve a Pareto front, noisy expected hypervolume improvement
accounts for uncertainty in the observed objectives when selecting a
batch~\cite{daultonParallelBayesianOptimization2021}.
A prospective palladium-film campaign illustrates the underlying trade-off between
electrical conductivity and processing temperature~\cite{macleodSelfDrivingPareto2022}.
The second is whether computational and experimental feedback are paired. FreeSolv
matches calculated and measured hydration free energies molecule by molecule (H), which
allows the discrepancy between fidelities to be quantified on exactly the candidates a
policy could query~\cite{mobleyFreeSolvDatabase2014,sabanzagilBestPracticesMultifidelity2025}.
Chen et al.\ combined calculated and measured band gaps in a multi-fidelity graph
model, illustrating how partially overlapping property data can support learning across
fidelities~\cite{chenLearningPropertiesOrdered2021}.
The nanoindentation study, by contrast, provides synthetic and physical evidence on
different systems~\cite{chawlaCostAwareBayesian2026}; such unpaired hybrid evidence shows
that a strategy works in both settings, but it cannot quantify how well simulated gains
transfer to experiment. That would require matched specimens or candidates measured
under comparable conditions.

\textit{Data takeaway.} This task family comes closest to the data that closed-loop
discovery requires, because its records are inherently sequential and many are
experimentally grounded. Its experimental evidence, however, is fragmented into
platform-specific campaigns, and its reproducible benchmarks rely on analytical
functions, calculations, replay, or emulators rather than on new measurements. Comparing
optimization policies across laboratories would therefore require shared resources that
record ordered decisions, execution costs, failed or infeasible proposals, and outcomes
measured under common protocols, together with matched computational and experimental
feedback for the same candidates.

\subsection{AI Model Evaluation}
\label{subsec:ai_model_evaluation}

AI model evaluation examines how well a model performs a specified materials research
task. Unlike the resources in the preceding sections, benchmarks do not merely supply
training data: they define what counts as progress. Every benchmark makes an implicit
claim through three design choices---the \emph{reference} against which outputs are
compared, the \emph{split} that separates familiar from unfamiliar cases, and the
\emph{oracle} that returns a verdict on each output. We therefore examine benchmarks as
scientific instruments in their own right. Of the 18 model-evaluation benchmarks included
in the quantitative assessment, 13 appeared in 2024--2026, and all rely on computational
oracles. Complementary evaluation studies illustrate how the choice of reference
structure, scoring method, and evaluation budget affects comparisons between models. Most
target generation and inverse design, where a model may be asked to generate a population
of candidates, reconstruct a crystal from its composition, design a material with a
target response, or select the next candidate for calculation. Crystal reconstruction can
be evaluated against one or more known structures at a given composition, while distinct
inverse designs may satisfy the same target spectrum.

\paragraph{What is compared: references, splits, and trade-offs.}
When a model generates a collection of molecules or materials, the object of evaluation
is the population it produces. Early molecular benchmarks established the basic
distinction: GuacaMol separates learning the distribution of known molecules from
generating molecules that satisfy a specified objective~\cite{benchmark11}, and MOSES
evaluates distribution learning against both a random test set and a set of held-out
molecular scaffolds~\cite{benchmark12}. Subsequent work showed that the reference itself
shapes the conclusion. In polymer design, the relative ranking of generators changed
between datasets of reported polymers and of hypothetical structures~\cite{benchmark5}.
Dismai-Bench holds the material system fixed, using disordered alloys and amorphous
silicon, so that local atomic environments can be compared directly between generated
and reference structures~\cite{benchmark3}. Aggregate scores can also hide trade-offs: in
LeMat-GenBench, models that generated a larger share of stable crystal candidates tended,
on average, to produce less novel and less diverse structures~\cite{benchmark1}. A
researcher selecting a generator for broad screening therefore needs to know both how
many candidates survive filtering and how much distinct chemical or structural space
they cover. Model performance also shifts across task formulations. MGB evaluates crystal
structure prediction, de novo generation, metal--organic framework structure prediction,
and out-of-distribution generation as separate tracks, illustrating how large language
models strong in distribution can still fail on unseen structural
families~\cite{benchmark19}. Similarly, the condensed-matter platform MatSciBench pairs
unconstrained crystal generation with generation conditioned on target formation
energies, separating distribution matching from property-directed
steering~\cite{benchmark22}.

The same logic applies to crystal structure recovery, in which a model is given a
composition and must reproduce the known structure. Even here, a single score is
ambiguous. In AtomBench, the model with the most accurate lattice parameters was not the
one with the smallest atomic-coordinate errors in reconstructing superconducting
crystals~\cite{benchmark9}. The set of targets matters as well: a model may reconstruct a
few polymorphs accurately while missing others at the same composition, which Martirossyan
et al.\ address by measuring coverage of reference polymorphs and penalizing unmatched
structures~\cite{benchmark15}. Finally, the split determines whether a benchmark tests
interpolation or extrapolation. Matbench-genmetrics partitions Materials Project records by
date of entry, so that models are evaluated on structures reported after their training
data~\cite{benchmark2}, and Kim et al.\ tested diffusion models on less familiar
compositions and on crystal cells larger than those seen in training~\cite{benchmark17}.
Such splits distinguish a model suited to filling gaps among familiar compounds from one
suited to searching a new chemical system. CSPBench compares 13 search, template, and
machine-learning-potential methods across 180 crystal targets~\cite{benchmark21}. A
follow-up study retained the 180-target design, replaced 35 targets that overlapped with
MP-20, and compared 12 generative models with template substitution. In a separate
ablation, CrystalFlow and EquiCSP lost up to 48\% of the targets they had previously
recovered within a held-out prototype family~\cite{benchmark33}. OPAL-Bench examines
another source of variation by separating standard and symmetry-informed prediction
tracks under threshold-free, polymorph-aware metrics, finding that geometric accuracy
does not strongly correlate with physical plausibility~\cite{benchmark20}.

\paragraph{From static scores to budgeted decisions.}
In inverse design, evaluation shifts from populations to individual designs, and from
resemblance to a reference toward attainment of a target. Because several geometries may
produce the same electromagnetic spectrum, Ren et al.\ evaluated proposed geometries by
computing their responses and comparing them with the target under a specified sampling
budget~\cite{benchmark16}; Ma et al.\ similarly showed that drawing multiple designs from a
model that produces diverse geometries changes the accuracy it can attain in nanophotonic
design~\cite{benchmark18}. IDToolkit evaluates inverse-design algorithms across three
nanophotonic tasks by simulating the optical response of each proposed
device~\cite{benchmark24}, while MatFormBench extends target-driven evaluation from
structures to materials formulations, using a synthetic physics-driven response function
to compare 39 algorithms on target attainment, search efficiency, and
robustness~\cite{benchmark23}. Physical validity requires checks specific to each material
class: MetamatBench examines geometric constraints such as connectivity in generated
mechanical lattices~\cite{benchmark14}, Tartarus evaluates molecular designs against
application-specific objectives for photovoltaic and light-emitting
materials~\cite{benchmark10}, and PhononBench tests generated crystals for unstable
vibrational modes, adding dynamical stability to the usual criterion of energy relative
to competing phases~\cite{benchmark4}.

The most recent benchmarks go further and evaluate decisions rather than outputs, asking
what a model finds with a limited number of calculations. Szymanski and Bartel compared
crystal generators with prototype enumeration and ion exchange under a common screening
procedure~\cite{benchmark8}. Ion exchange was more effective at identifying stable new
compounds related to known ones, whereas generative models more readily proposed new
structural frameworks; which method is preferable thus depends on the intended discovery,
and comparisons without simple baselines can overstate the advantage of generative
models. Interactive environments make the budget explicit. In CrystalGym, a policy modifies
a crystal in response to calculated properties such as band gap or bulk
modulus~\cite{benchmark6}, and in MADE, a policy chooses which candidate to evaluate next
while its performance is tracked as the budget for stability evaluations is
spent~\cite{benchmark7}. Comparing the number of distinct stable candidates found after the
same number of evaluations reveals whether a policy makes better use of expensive
calculations. In molecular optimization, PMO applies the same fixed-budget principle
across 25 algorithms under a 10,000-query oracle limit, showing that many recent
generative methods fail to outperform simpler baselines such as genetic
algorithms~\cite{benchmark25}. Together, these budgeted settings bring model evaluation
close to the sequential setting of
Section~\ref{subsec:optimization_experiment_recommendation}, but with a computational
rather than an experimental feedback loop.

\paragraph{Where the verdict comes from.}
Across all these benchmarks, the final arbiter is computational: a known structure from a
database, a density functional theory (DFT) energy, a computed spectrum, a docking score,
or a machine-learned interatomic potential (MLIP). Each oracle can be exploited when it is
treated as the objective rather than as an approximation of it. GenBench3D provides a
direct illustration: implausible ligand conformations can inflate docking scores, so a
model may appear to improve while generating physically unreasonable
structures~\cite{benchmark13}. Three-dimensional molecular generation illustrates how
strongly the verdict depends on the chosen check. A reanalysis of GEOM-Drugs corrected
the valence definitions and bond-order calculations used to assess chemical validity and
introduced a GFN2-xTB reference for geometry and energy~\cite{benchmark28}. Across nine
diffusion models, most performed worse on three-dimensional metrics than on measures of
molecular graph quality~\cite{benchmark29}. Moving beyond single-conformer quality,
MolGenBench evaluates both pocket-conditioned de novo generation and hit-to-lead
optimization, showing that improved 3D conformations still leave weak virtual-screening
and target bioactivity coverage~\cite{benchmark30}. Taking a separate feasibility angle,
Liu et al.\ evaluate synthesizability via round-trip consistency between a retrosynthetic
planner and a forward reaction predictor~\cite{benchmark31}---a stricter check than
heuristic scores, though still reliant on learned planning models. The use of learned
oracles adds a further risk. PhononBench labels the dynamical stability of 108,843
generated crystals with the MatterSim potential, calibrated against DFT~\cite{benchmark4}.
This greatly increases labeling throughput, but when training data, generators, and
evaluators share an MLIP lineage, their errors may be correlated, and agreement between
model and oracle may then reflect shared biases rather than physical validity.
Independent reference calculations and explicit version tracking of datasets and models
are therefore essential. More fundamentally, none of the benchmarks reviewed here follows
a ranked candidate into the laboratory, so a higher leaderboard position has not yet been
shown to yield more materials that can be made and that meet their targets.

\textit{Data takeaway.} Benchmarks for materials AI have matured rapidly, from
distributional metrics to leakage-aware splits, physical validity checks, and budgeted
interactive environments. They now help researchers choose a generator, identify chemical
systems in which reconstruction is unreliable, and prioritize candidates for more
expensive calculations. Their verdicts, however, remain computational throughout, so a
benchmark ranking certifies agreement with a proxy rather than experimental success.
Establishing whether model-guided decisions improve discovery would require records that
follow the same candidate from recommendation through attempted synthesis and
characterization, including failed preparations alongside successful ones. Only with such
records can the fraction of recommendations that yield a material with the intended
property be estimated.
\subsection{Structural Patterns Across the Discovery Pipeline}
\label{subsec:Summary}

\begin{figure}[h]
  \centering
  \includegraphics[width=1\textwidth]{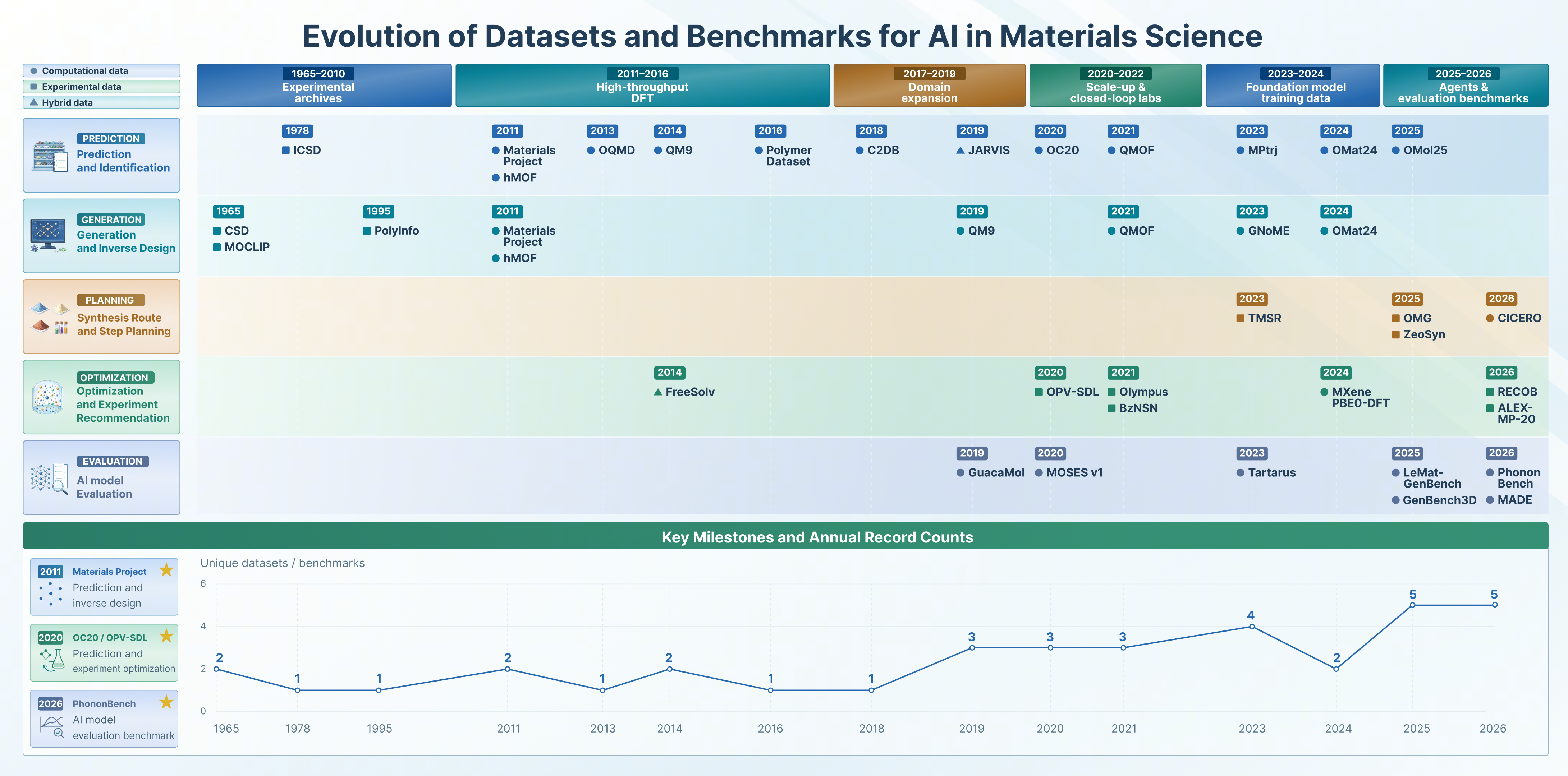}
  \caption{Key datasets enabling AI-driven materials discovery.}
  \label{fig:time-line}
\end{figure}
As shown in Fig.~\ref{fig:time-line}, the past decade has seen computational data production scale up and become increasingly automated, while the systematic capture and structuring of experimental data remain at an early stage. Three main developments stand out:

\paragraph{\textcolor{sectionblue}{Experimental datafication remains a key infrastructure gap.}}
Materials AI dataset growth has been driven predominantly by simulation-based
resources, while the annual number of experimental datasets has remained
nearly constant since 2020. Experimental resources also exhibit a marked
imbalance: large literature-derived collections primarily contain
structure--property records, whereas datasets supporting experimental
decision-making typically comprise only \(10^2\)--\(10^4\) records.
Although emerging resources enrich experimental data with process trajectories,
multimodal pairings, and decision histories, their limited scale highlights
the need for structured experimental-process databases that capture operational
sequences, resource use, and unsuccessful experiments~\cite{kononova_text-mined_2019,wang_dataset_2022,
10.1145/3746252.3761359,szymanski_autonomous_2023}.


\paragraph{\textcolor{sectionblue}{Simulation-data scaling is shifting toward MLIP-based labeling.}}
Large DFT-derived resources, from QM9~\cite{t01Ramakrishnan2014QM9} to OC20~\cite{t01Chanussot2021OC20}, OMat24~\cite{t01BarrosLuque2026OMat24}, and OMol25~\cite{t01Levine2025OMol25}, illustrate
how computational labeling has expanded materials AI datasets. PhononBench
(2026) signals a further shift: it uses a machine-learned interatomic potential
(MLIP) to label the dynamical stability of \textbf{108,843 AI-generated
crystals}, with DFT serving as a calibration reference. This approach can
increase labeling throughput, but may also introduce correlated errors when
training data, generative models, and evaluation oracles share an MLIP lineage.
Independent DFT validation and explicit dataset and model version tracking
are therefore essential for reliable evaluation.

\paragraph{\textcolor{sectionblue}{Evaluation benchmarks are increasingly diagnostic, but their verdicts
remain computational or retrospective.}}
The 33 evaluation benchmarks reviewed here span distributional quality metrics,
leakage-aware and time-based splits, physical stability checks,
out-of-distribution tests, and closed-loop efficiency under fixed evaluation
budgets. Their scope has broadened considerably, but the evidence used to judge
model outputs has changed much less. Many benchmarks draw reference structures
or records from experiments, yet score outputs with density functional theory,
machine-learned interatomic potentials, semi-empirical methods, docking,
physical simulators, or synthetic oracles. None follows top-ranked candidates
into prospective synthesis and characterization, so benchmark rankings reflect
computational or retrospective performance rather than experimental discovery.
Closing this gap requires evaluation protocols that link predictions and
synthesis plans to measured outcomes for the same candidates, record failed
attempts, and test at least a subset of top-ranked proposals in prospective
experiments.

\section{Expert-Informed Assessment of Materials AI Datasets}
\subsection{Scoring Criteria and Assessment Procedure}
\label{subsec:scoring_criteria}

\begin{figure}[h]
  \centering
  \includegraphics[width=1\textwidth]{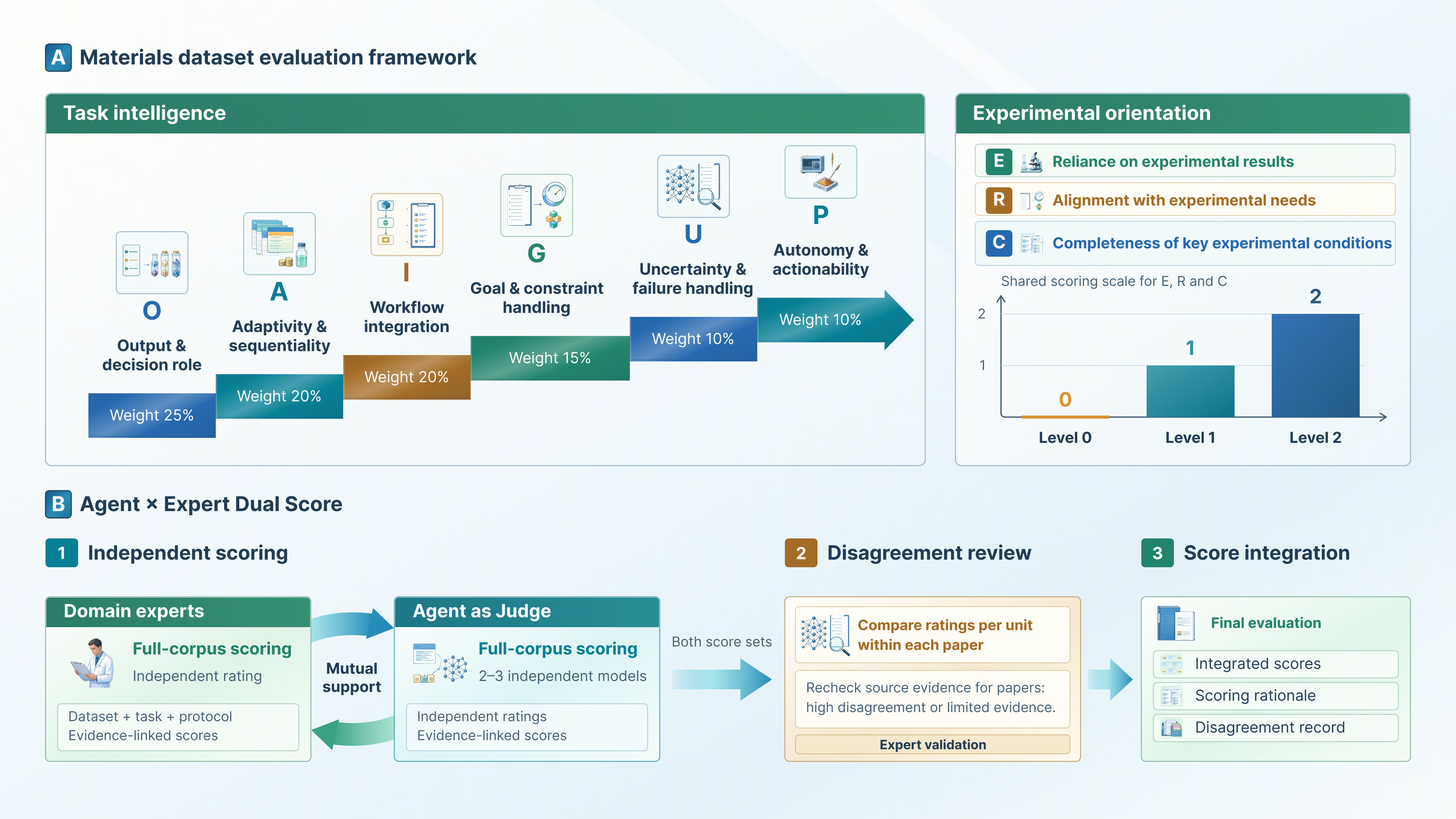}
  \caption{\textbf{Scoring criteria and assessment procedure of the data resource.} A) Task intelligence and experimental orientation are used for evaluation; B) We used a dual-track annotation approach involving both experts and AI agents to reduce the impact of expert subjectivity and agent uncertainty.}
  \label{fig:scoring}
\end{figure}

\paragraph{Evaluation Rubric.}
As shown in Fig.~\ref{fig:scoring}, to systematically characterize the task-supporting capabilities and experimental relevance of datasets for AI-enabled materials research, we propose a two-axis evaluation rubric comprising \textbf{\textit{Task Intelligence}} and \textbf{\textit{Experimental Orientation}}. Rather than relying on dataset size, predictive accuracy, or the presence of experimental data as a single criterion, the rubric examines the levels of intelligent behavior supported within
demonstrated task and evaluation settings, together with the extent to which these tasks address real experimental needs. \textbf{Task Intelligence} characterizes the progression from static prediction toward feedback-driven decision-making and autonomous execution through six dimensions: output and decision role, adaptivity and sequentiality, workflow integration, goal and constraint handling, uncertainty and
failure handling, and autonomy and actionability. \textbf{Experimental Orientation} assesses the connection between data and practical experimental problems through three dimensions: dependence on experimental outcomes, alignment with experimental needs, and completeness of critical experimental conditions (see Box1 in Appendix).

\subsection{Result and Analysis}
\label{subsec:dataset_scores}

\begin{figure}[h]
  \centering
 \includegraphics[width=1\textwidth]{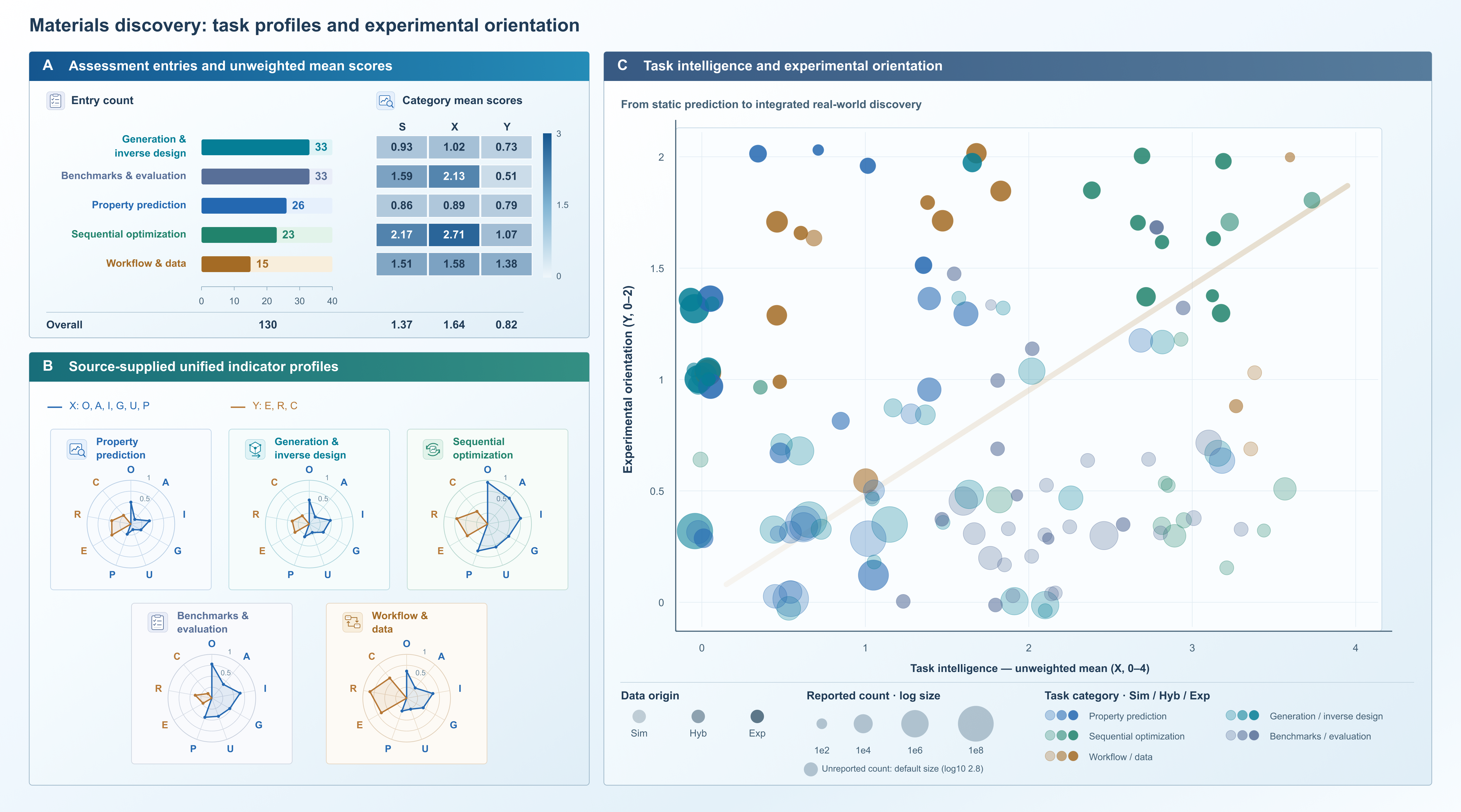}
  \caption{\textbf{The Discovery Landscape of Materials AI Datasets}(A) Overview of evaluation results. (B) Two-Axis Capability Profiles across Five Task Families, where each radar corresponds to one task family. The blue hexagon spans the six X indicators (O/A/I/G/U/P) and the orange triangle the three Y indicators (E/R/C), both using per-dimension final means normalised to 0–1 by range. (C) Two-axis map of 115 scored datasets, where X indicates task intelligence, Y indicates experimental orientation; bubble size = data volume, hue = task family, shade = data type. }
  \label{fig:analysis}
\end{figure}

Fig.~\ref{fig:analysis}(A) positions datasets by task intelligence and experimental orientation. The accompanying nine-dimensional radar profiles show how different kinds of data support different stages of AI-enabled materials discovery. Sequential Optimization is the only task family that scores high on both axes and accounts for 12 of the 20 datasets in the upper-right quadrant, where experimental feedback can inform successive decisions. Benchmarks \& Evaluation supports sophisticated decision protocols tested primarily against computational proxies, while Workflow \& Data contains the richest experimental records but makes limited use of them for adaptive planning. Three gaps recur across task families: (1) Adaptivity is unevenly represented, with 50 datasets scoring zero and only three receiving full marks; (2) Uncertainty handling is the weakest task-intelligence dimension (mean $=1.13$), limiting the use of uncertainty to guide the next experiment; (3) Experimental condition reporting is also sparse, with 43\% of datasets scoring zero, making failures harder to interpret and results harder to reproduce. Overall, current data better support generating recommendations and integrating them into workflows than revising decisions in response to uncertain or failed experiments.

Fig.~\ref{fig:analysis}(B) reveals how the AI for materials field currently approaches discovery through data. The scatter plot is not merely a dataset assessment but a map of discovery paradigms: each point represents a choice about what kind of knowledge AI systems are asked to generate and from what empirical foundation. The Pearson correlation between task intelligence (X) and experimental orientation (Y) is only $r = 0.055$, exposing a fundamental characteristic of the field's current state: \textbf{the sophistication of the discovery task an AI system confronts and the proximity of that task to experimental reality have evolved along nearly independent trajectories.} A team can design highly intelligent sequential decision protocols without grounding them in experimental validation, or accumulate rich experimental archives without organizing them to support intelligent discovery strategies. Intelligence does not automatically deliver experimental impact, nor does experimental data guarantee intelligent use.

\paragraph{From Big Data to Small Closed Loops}
Large volume belongs to static label libraries (Materials Project, OC20) supporting predict-and-screen discovery, whereas closed-loop discovery data are counted in experiments---naturally small and refined, with each decision carrying experimental feedback. The field is shifting from big-data-driven discovery to small-data closed-loop discovery; data efficiency replaces data scale as the key variable. The timeline corroborates this paradigm shift: count peaks in 2020 ($n=13$) and 2025 ($n=24$) correspond to supply waves of property prediction and generative models, while quality peaks in 2021 and 2026 correspond to clusters of closed-loop optimization and self-driving laboratories. During the 2023--2025 surge, the mean composite score hovered at $\bar{S}=1.30$--$1.60$, which means that new supply still follows old paradigms---prosperity in quantity does not equate to prosperity in discovery capability.

\paragraph{Toward Real-World Discovery}
The field map reveals three distinct zones: static infrastructure and dormant experimental records occupy the left, \textit{in silico} intelligence emerges at lower right, while autonomous experimental discovery remains scarce at upper right. The next phase of AI-empowered materials discovery requires bridging experimental knowledge with intelligent capability rather than expanding any single region in isolation.

\begin{enumerate}
    \item \textbf{Activate the experiment-rich stock} Convert real measurement and synthesis records into sequential discovery tasks bringing existing experimental data into AI decision loops---yielding new autonomous-discovery data without new experiments, as nanoindentation and A-Lab demonstrate.

    \item \textbf{Anchor intelligent environments with experiments} Embed real-experiment checkpoints in MADE, Tartarus, CrystalGym, etc., blocking proxy overfitting and making ``AI discovered'' claims experimentally testable.

    \item \textbf{Replicate closed-loop exemplars} Open-source SDL and high-throughput task protocols and pursue cross-lab reproduction, turning autonomous discovery from singleton apparatuses into a replicable paradigm.

    \item \textbf{Build autonomy infrastructure} Develop operational criteria and evidence templates for A/U/G, establish a minimum experimental-condition reporting checklist for polarized C, and implement permanent dual-source review---making ``continuous adjustment under uncertainty'' a measurable, trainable capability.
\end{enumerate}


To make these assessments reusable and continuously updatable, we provide an interactive companion website DCAI4M (\url{https://kg4sci.github.io/DCAI4M/}), which hosts every reviewed dataset together with its two-axis scores and the full, evidence-traceable evaluation reports. The site supports browsing and filtering by task category, data type, and material system, and offers statistical overviews of the data landscape through distribution charts and a development timeline.
\section{Discussion: From Data Inventory to Discovery Infrastructure}
The landscape analysis in Sections~2 and~3 describes \emph{what} data
the field holds. Here we ask \emph{why} the ecosystem has taken this shape, what this
implies for the kind of discovery AI can currently claim, and how the notion of a
materials dataset may need to change as AI systems move from prediction toward
autonomous decision-making.

\subsection{Why do AI-recommended materials remain difficult to reproduce?}

\paragraph{Do current datasets adequately describe the materials we aim to synthesize and reproduce?}

Not fully. Most existing datasets represent a material as a composition, an idealized periodic structure, and one or more computed properties. This representation is useful for screening large chemical spaces, but it does not necessarily define the specimen that would be obtained in the laboratory. The experimentally realized material may differ from its computational representation in phase composition, defect concentration, degree of disorder, crystallinity, grain size, porosity, morphology, or interfacial structure. These differences can substantially affect the measured property while remaining invisible in a structure--property benchmark. The problem is further compounded by the selective nature of experimental validation: only a small number of high-confidence or high-performing candidates are typically synthesized, providing little information about failed candidates, unconfirmed phases, or the performance of the generated library as a whole.

The distinction between a computational target and an experimental specimen is evident in the example of MatterGen, which reported a measured bulk modulus of 169~GPa for a synthesized compositionally disordered sample against a target value of 200~GPa. The difference cannot be interpreted from these two numbers alone. It may reflect a mismatch between the generated structure and the synthesized specimen, disorder or secondary phases in the sample, porosity or density effects, the measurement protocol, or genuine error in the model prediction. Establishing which explanation is most plausible requires a provenance record linking the computational candidate to the synthesis, the resulting specimen, the characterization data, and the measurement uncertainty. Future benchmarks should therefore move beyond candidate-level labels and adopt specimen-centred representations in which the material identity, physical state, processing history, and measured properties are explicitly connected.

\paragraph{What process data are missing between predicted candidates and actionable synthesis protocols?}

The main gap is not simply the absence of additional recipe fields, but the lack of a process-aware representation of synthesis. A predicted candidate becomes experimentally actionable only when it can be connected to a sequence of operations carried out under specified constraints. These constraints include the chemical form and purity of the feedstocks, their quantities and ratios, the order in which they are combined, mixing and deposition procedures, atmosphere, pressure, heating and cooling profiles, dwell times, equipment, sample scale, and post-treatment. They also include the observations that determine whether the intended pathway is being followed, such as intermediate phases, colour or morphology changes, gas evolution, phase purity, yield, and the presence of competing products. Without this information, a synthesis record describes an endpoint but not the process by which that endpoint was reached.

Existing literature-derived datasets provide important starting points. Kononova et al. and Wang et al. compile large numbers of synthesis records, while AlchemyBench includes recipes, equipment, procedures, and characterization. However, records of successful procedures alone provide limited evidence about why a route succeeds, which variables are essential, and where the process fails. The absence of unsuccessful attempts and near-miss outcomes also makes it difficult to distinguish causal process variables from incidental details inherited from a particular laboratory or publication. This limitation is especially important because thermodynamic descriptors can identify favourable products without establishing kinetic accessibility, reaction pathways, or a usable process window. A benchmark intended to assess synthesis planning should therefore evaluate whether a proposed protocol is executable and produces the intended specimen under a defined experimental budget, rather than whether its textual form resembles a previously reported recipe. Generated protocols should also be subjected to independent experimental or expert feasibility checks.

\paragraph{Under what conditions can synthesis outcomes be reliably reproduced?}

Reliable reproduction is not a binary property of a synthesis route. It has at least three levels: repeatability within a laboratory and under nominally identical conditions, robustness to controlled perturbations of the process, and reproducibility across laboratories, instruments, operators, and material batches. Each level requires a different type of evidence. It is therefore necessary to define what is being reproduced: the existence of a sample, the intended composition and phase, the specimen state and microstructure, or a target property within a specified tolerance. A route that produces a nominally correct composition once may still be inadequate if the phase purity, yield, microstructure, or measured performance varies substantially between batches.

Assessing reproducibility requires experimental outcomes to remain linked to the conditions that generated them. Relevant records include replicate syntheses, batch-to-batch variation, precursor quality, equipment and scale, deviations from the nominal protocol, phase and composition analysis, yield, property distributions, and measurement uncertainty. These records are also needed to estimate the width of the process window: a single successful point in parameter space cannot establish whether a route is robust or depends on narrowly tuned conditions. Cross-laboratory comparisons require the same information, together with sufficient detail about instruments, sample handling, and measurement protocols to separate differences in synthesis from differences in characterization.

The current evidence base therefore demonstrates that particular materials can be synthesized under particular reported conditions, but it rarely establishes that the corresponding route is transferable or reproducible across conditions. Future benchmarks should distinguish one-off synthesis demonstrations from systematic reproducibility studies and should include prospective replication, controlled perturbation of process variables, and, where possible, cross-laboratory validation. Such benchmarks would shift the objective from predicting whether a material is synthesizable in principle to estimating the conditions under which it can be synthesized reliably.

\subsection{Do smarter AI models discover more materials?}

\paragraph{Does higher task intelligence lead to more experimentally grounded materials discovery?}
Current benchmark evidence does not show that it does. Task intelligence and experimental orientation are nearly uncorrelated, indicating that more demanding AI tasks do not, by themselves,
provide stronger grounding in experimental outcomes. Most of benchmark rely on computational data or simulated
responses. Even experiment-informed resources such as Olympus and the
experimental materials optimization datasets assess methods through
emulators or retrospective replay, rather than using prospective experiments
as the final arbiter. 

Thus, higher task intelligence can improve the sophistication of a benchmark
without increasing its experimental grounding. The relevant distinction is
between evaluating more complex decisions and testing whether those decisions
lead to materials that can be synthesized, measured, and reproduced. Current
evidence supports the former more strongly than the latter. Establishing a
link between task intelligence and experimentally grounded discovery will
require benchmarks to include real experimental checkpoints and to report
the conditions and outcomes needed to verify the resulting materials.

\paragraph{Where can AI researchers make progress now?}
A practical starting point is a task with an existing benchmark, a specific limitation in current methods, and underlying data that can be reused or reprocessed. Several areas in our review meet these criteria:

\begin{itemize}
  \item \textbf{Crystal generation and reconstruction.}
  LeMat-GenBench evaluates generated crystals and exposes a trade-off: models producing a larger share of stable candidates tend to produce less novel and less diverse structures. AtomBench also shows that the model with the most accurate lattice parameters need not have the smallest atomic-coordinate errors. Researchers can use these benchmarks to improve multi-objective evaluation and generation methods. Materials Project and Alex-MP-20 provide computational structures and labels as starting data for this work.

  \item \textbf{Generalization to unfamiliar structures and compositions.}
  Existing evaluations test performance on time-based Materials Project splits, less familiar compositions, and crystal cells larger than those represented in training. These settings provide concrete tests of whether a model can generalize beyond familiar examples. Materials Project records provide a base dataset that can be split or reprocessed for these evaluations.

  \item \textbf{Synthesis-route and procedure generation.}
  AlchemyBench evaluates recipe and procedure generation, while the Kononova and Wang collections provide literature-derived synthesis records. ZeoSyn provides 23,961 recipes for zeolite synthesis-route generation, and DiffSyn demonstrated experimental synthesis of UFI zeolite using a generated route. Researchers can build on these resources to improve precursor recommendation, procedure completeness, and route feasibility. The records may require normalization or task-specific reprocessing before training and evaluation.

  \item \textbf{Sequential selection under a fixed evaluation budget.}
  MADE and CrystalGym provide benchmarks for choosing candidates or actions as computational evaluations are spent. Comparisons of crystal generators with prototype enumeration and ion exchange show that the preferred method depends on the discovery objective: ion exchange was effective for stable compounds related to known materials, while generative models more readily proposed new structural frameworks. Existing candidate spaces and benchmark tasks support method development, while experimental checks are needed to determine whether computational gains transfer to laboratory discovery.
\end{itemize}

These examples answer where AI researchers can start: at benchmarked tasks with identifiable method gaps and reusable data. They also define the limit of that answer. Reusable simulation or literature data can support AI-method development, but improvements on those tasks do not by themselves establish that a model has discovered a reproducible material.

\subsection{Why the gap persists?}

These tensions are not merely technical. They reflect how materials knowledge is
produced, reported, and rewarded.

\paragraph{Publication filters out decision-relevant evidence.}
Journals reward successful syntheses and record-breaking properties, so literature-mined
corpora inherit a strong positive-result bias. Failed experiments, which are among the
most informative records for learning feasibility boundaries~\cite{raccuglia2016machine},
typically remain in laboratory notebooks. Any model trained on published recipes
therefore learns what has worked, but not where the boundary of feasibility lies.

\paragraph{Reporting standards target findability, not decision-readiness.}
FAIR principles~\cite{wilkinson2016fair,draxl2018nomad,scheffler2022fair} have improved how data are found and reused,
but a FAIR-compliant dataset can still omit the processing history, instrument state,
or decision rationale needed to replay a discovery campaign. Discovery requires a
stronger standard: data that preserve not only results, but also the decisions and
conditions that produced them.

\paragraph{Costs and incentives are asymmetric.}
A single experimental data point can cost orders of magnitude more than a calculation,
while dataset papers receive limited academic credit relative to model papers.
Self-driving laboratories~\cite{stach2021autonomous,abolhasani2023rise,tom2024selfdriving} generate exactly the decision traces the field lacks, but
their records are rarely released in reusable form, because each platform uses its own
formats, protocols, and control software.

\paragraph{Communities remain partially separated.}
Machine-learning researchers favor clean, standardized benchmarks; experimentalists
favor domain-specific, condition-rich records. The decoupling in our data map partly
mirrors this disciplinary divide. Closing it requires shared evaluation protocols that
both communities regard as meaningful, rather than more data from either side alone.

\subsection{Toward discovery-ready data}

Taken together, these observations suggest that the unit of value in materials AI is
shifting from the \emph{dataset as a table of labels} to the \emph{dataset as a record
of decisions}. We propose the term \emph{discovery-ready data} for resources that
preserve, in addition to inputs and outcomes:\textbf{ (i)~the decision context}, namely what
alternatives were available and why one was chosen; \textbf{(ii)~complete experimental
conditions and provenance;} \textbf{(iii)~negative and failed outcomes;}\textbf{ (iv)~uncertainty
estimates for both predictions and measurements;}and \textbf{(v)~explicit linkage between
computational predictions and experimental results for the same candidates}. Few current resources satisfy all five criteria, but none is beyond reach:
each corresponds to information that most laboratories already generate but do not
systematically publish.

This reframing has a practical consequence. Much of the gap identified here can be
narrowed by reorganizing existing evidence rather than by collecting new
measurements. Dormant experimental archives can be restructured into sequential
decision tasks; replayed campaigns such as the nanoindentation closed loop and A-Lab
show that this is feasible. Intelligent environments such as MADE can be anchored to
experimental checkpoints, as GenBench3D partially demonstrates. The data needed to
train and test autonomous discovery thus already exist in fragments; the challenge is to
assemble them into a coherent infrastructure.

\subsection{Limitations of this assessment}

Our scores characterize what a resource \emph{demonstrably supports} in its published
form, not what it could support after reprocessing; a low score therefore indicates
unrealized rather than absent potential. The two-axis rubric, although validated by
domain experts and frontline researchers, inevitably involves judgment at boundary
cases, and the agent-assisted retrieval may miss evidence reported outside the primary
publication. We therefore release all scores and evidence reports through DCAI4M, so
that the assessment can be audited, contested, and updated by the community.


\section*{Challenges and outlook}

Closing the gap between data that support prediction and data that support discovery
requires progress along five fronts (see Box~2 in Appendix).

\textbf{Activating experiment-rich data for sequential decision-making:}
Experimental records are abundant in the literature and in laboratory archives, yet
they are mostly organized as static structure--property tables. Converting these
measurement and synthesis records into sequential discovery tasks, in which each
record is paired with the alternatives available and the outcome that followed, could
bring existing experimental data into AI decision loops without new experiments.
Retrospective optimization on nanoindentation data and the A-Lab workflow
\cite{chawlaCostAwareBayesian2026,szymanski_autonomous_2023} illustrate this route. Applied at
scale, it would yield autonomous-discovery data from the experimental stock that
already exists.

\textbf{Recording decisions, failures, and uncertainty:}
Current resources better support generating recommendations than revising them.
Adaptivity is unevenly represented, with 50 datasets scoring zero and only three
receiving full marks, and uncertainty handling is the weakest task-intelligence
dimension (mean = 1.10). Recording the candidate set, the acquisition criterion, and
the outcome of each round, together with failed and inconclusive runs and
measurement repeatability, can allow models to learn when a recommendation should be
deferred to experiment. Operational criteria and evidence templates for these
dimensions would make continuous adjustment under uncertainty a measurable and
trainable capability.

\textbf{Reporting conditions and provenance for decisions:}
Experimental condition reporting is sparse: 40\% of datasets score zero on
completeness of critical conditions, which makes failures harder to interpret and
results harder to reproduce. Existing reporting standards primarily target
findability and accessibility \cite{wilkinson2016fair,scheffler2022fair}, whereas
decision-making additionally requires precursors, processing history, instrument
settings, and a label that distinguishes measured, calculated, and model-generated
values. A minimum experimental-condition checklist, tied to specific samples or
standardized protocols, could be adopted at the point of data deposition rather than
reconstructed afterwards.

\textbf{Anchoring intelligent environments and benchmarks in experiments:}
Benchmarks are a fast-growing frontier: 24 of the 33 reviewed here appeared in
2024--2026, and they increasingly test closed-loop efficiency,
out-of-distribution generalization, and budget-aware search. Their verdicts,
however, remain computational or retrospective. Most score outputs with density
functional theory, machine-learned interatomic potentials, simulators, or
synthetic oracles. 
None follows top-ranked candidates into prospective synthesis and
characterization, so gains on these benchmarks may reward proxy optimization
rather than genuine discovery. A tiered protocol could narrow this gap. All
submissions would receive computational scores, leading methods would be tested
against held-out experimental records, and a small set of top-ranked candidates
would be synthesized and characterized in partner laboratories.

\textbf{Replicating closed-loop exemplars and building autonomy infrastructure:}
Task intelligence and experimental orientation are nearly uncorrelated
($r = 0.055$), and Sequential Optimization is the only task family that scores high on
both axes. Autonomous discovery thus remains largely a collection of singleton
apparatuses. Open-sourcing self-driving-laboratory and high-throughput task
protocols, pursuing cross-laboratory reproduction, and maintaining versioned schemas
and interoperable interfaces could turn closed-loop discovery into a replicable
paradigm. Coupled with continuously updated, evidence-traceable assessments such as
DCAI4M, this infrastructure would allow the field to track whether data are becoming
decision-ready rather than only larger.
\section*{Code and Data Availability}
The code and data for the agent-as-a-judge evaluation are publicly available at \url{https://github.com/kg4sci/DCAI4M/}, and the results can be viewed at \url{https://kg4sci.github.io/DCAI4M/}.

\section*{Acknowledgements}
This work was supported in part by the National Natural Science Foundation of China
under Grants 22403103, 62506357, T2322027, T2600049 and T2622035, and the National Key R\&D Program of China under Grants 2026ZD0127102, and in part by the
Shanghai Key Laboratory of Electrochemical and Thermochemical Conversion for
Resources Recycling under Grant 24dz2260400.
We acknowledge the support from the National Artificial Intelligence Application Pilot Base.
\section*{Competing interests}
The authors declare that they have no competing interests.
\newpage
\appendix
\section*{Appendix}
\begin{tcolorbox}[enhanced, breakable, colback=okgreen!6!white, colframe=okgreen,
  boxrule=0.5pt, arc=0pt, left=6pt, right=6pt, top=3pt, bottom=3pt,
  coltitle=white, colbacktitle=okgreen, fonttitle=\sffamily\bfseries,
                  title={\textbf{Box 1 \textbar{} Two-axis assessment of materials AI data resources}},
                  fonttitle=\sffamily]
\footnotesize
Rather than relying on dataset size, predictive accuracy, or the mere presence of
experimental data, we assess each resource along two axes. 


\medskip
\textbf{Task intelligence ($X$): six dimensions, each scored 0--4}

\smallskip
\renewcommand{\arraystretch}{1.2}
\setlength{\tabcolsep}{3pt}
\begin{tabularx}{\linewidth}{@{}>{\bfseries}l >{\raggedright\arraybackslash}p{1.9cm}
    >{\raggedright\arraybackslash}X >{\raggedright\arraybackslash}X
    >{\raggedright\arraybackslash}X >{\raggedright\arraybackslash}X
    >{\raggedright\arraybackslash}X@{}}
\toprule
 & \textbf{Dimension} & \textbf{0} & \textbf{1} & \textbf{2} & \textbf{3} & \textbf{4} \\
\midrule
O & Output and decision role
  & No substantive machine-learning task; data processing or rule-based handling only.
  & Prediction of a single property or label.
  & Multi-property prediction, candidate ranking, or risk assessment.
  & Candidate generation, inverse design, or goal-directed design.
  & Decides the next candidate, experiment, resource allocation, or discovery
    strategy. \\
\addlinespace
A & Adaptivity and sequentiality
  & Fully static, one-shot prediction.
  & Conditional prediction or generation that does not update its behavior with new
    results.
  & One-shot active screening.
  & Multi-round sequential optimization using simulated or offline feedback.
  & Multi-round, feedback-driven adaptive closed loop. \\
\addlinespace
I & Workflow integration
  & No machine-learning workflow.
  & A single model performs a single task.
  & An enhanced version of a single task.
  & Multiple models or modules connected in sequence.
  & Integrated discovery system linking several stages (generation, prediction,
    screening, experiment planning, feedback update). \\
\addlinespace
G & Goal and constraint handling
  & No explicit optimization objective or constraint.
  & A single optimization objective.
  & A single objective with static constraints.
  & Multi-objective or multi-constraint optimization.
  & Dynamic, multi-objective decisions with resource constraints. \\
\addlinespace
U & Uncertainty and failure handling
  & Deterministic outputs only.
  & Basic uncertainty is reported but does not affect strategy.
  & Uncertainty is used to screen candidates.
  & Noise, failures, and negative results are explicitly handled.
  & Uncertainty drives a risk-aware search strategy. \\
\addlinespace
P & Autonomy and actionability
  & Prediction output only.
  & Provides recommendations; action rules are set by humans.
  & Executes a fixed workflow automatically.
  & Selects the next action automatically from feedback.
  & Autonomously plans, executes, monitors, and corrects the entire process. \\
\bottomrule
\end{tabularx}

\medskip
\textbf{Experimental orientation ($Y$): three dimensions, each scored 0--2}

\smallskip
\begin{tabularx}{\linewidth}{@{}>{\bfseries}l >{\raggedright\arraybackslash}p{1.9cm}
    >{\raggedright\arraybackslash}X >{\raggedright\arraybackslash}X
    >{\raggedright\arraybackslash}X@{}}
\toprule
 & \textbf{Dimension} & \textbf{0} & \textbf{1} & \textbf{2} \\
\midrule
E & Dependence on experimental outcomes
  & No real experimental outcomes; evaluation uses only simulated or proxy labels.
  & Experimental outcomes are used for training, calibration, or a few illustrative
    cases, but do not form a formal experimental test.
  & Real experimental outcomes form the formal basis of testing; performance can be
    evaluated on experimental data alone. \\
\addlinespace
R & Alignment with experimental needs
  & Data provide only idealized properties or proxy labels, unrelated to a specific
    experimental use.
  & Data explicitly target an experimental need but omit key constraints required to
    meet it.
  & Data and candidate space support a well-defined experimental decision, including
    the relevant objectives and key constraints (or guarantee them by design). \\
\addlinespace
C & Completeness of critical experimental conditions
  & Only material identity and outcome are provided; conditions needed to interpret the
    result are missing.
  & Some key conditions are provided, but missing information affects interpretation
    or comparison.
  & Key preparation, processing, and measurement conditions required for the task are
    provided and traceable to specific samples or standardized protocols. \\
\bottomrule
\end{tabularx}

\medskip
\textbf{Expert \(\times\) Agent Collaborative Scoring Method.}
To improve reliability, traceability, and efficiency, we employ a collaborative scoring method that combines domain experts with an agent as judges. The agent retrieves and organizes evidence and produces preliminary judgments according to the predefined rubric. Domain experts assign scores independently. Substantial disagreements between the agent and the initial domain expert are escalated to an additional domain expert, who verifies the supporting evidence and determines the final score. In total, 130 resources were scored. Axis values are obtained as average score. All scores and evidence reports are openly available through DCAI4M.

\medskip
\textbf{Interpretation.} Scores characterize what a resource \emph{demonstrably supports}
in its published form, not what it could support after reprocessing. A low score
therefore indicates unrealized rather than absent potential.
\end{tcolorbox}

\begin{tcolorbox}[enhanced, colback=okgreen!6!white, colframe=okgreen,
  boxrule=0pt, leftrule=2.5pt, arc=0pt, left=6pt, top=3pt, bottom=3pt,coltitle=white, colbacktitle=okgreen, fonttitle=\sffamily\bfseries,
  title={Box 2 \textbar{} Discovery-ready data: a minimum checklist}]

A dataset is \emph{discovery-ready} when it allows an AI system not only to learn a
mapping, but also to make, revise, and validate decisions. We propose five criteria.
\begin{enumerate}
  \item \textbf{Decision context.} The alternatives available at each step, the option
        selected, and the rationale or acquisition criterion used.
  \item \textbf{Conditions and provenance.} Precursors, processing history, instrument
        settings, and environment, together with a label indicating whether each record
        is measured, calculated, or model-generated, and the version of any model used.
  \item \textbf{Negative outcomes.} Failed syntheses, out-of-specification products,
        and inconclusive measurements, recorded with the same fidelity as successes.
  \item \textbf{Uncertainty.} Measurement repeatability and prediction uncertainty,
        sufficient to decide when a recommendation should be deferred to experiment.
  \item \textbf{Computation--experiment linkage.} Matched identifiers linking
        predictions and measurements for the same candidate, specimen, and conditions.
\end{enumerate}
Each criterion corresponds to one of the gaps identified in this review: adaptivity,
condition reporting, failure handling, uncertainty handling, and validation.
\end{tcolorbox}

\FloatBarrier
\bibliographystyle{unsrt}
\bibliography{references}

\end{document}